\PassOptionsToPackage{table}{xcolor}
\documentclass{article}
\usepackage[OT1]{fontenc}

\usepackage{iclr2027_conference,times}

\usepackage{amsmath,amsfonts,bm}

\def\eqref#1{equation~\ref{#1}}

\def\1{\bm{1}}

\DeclareMathAlphabet{\mathsfit}{\encodingdefault}{\sfdefault}{m}{sl}
\SetMathAlphabet{\mathsfit}{bold}{\encodingdefault}{\sfdefault}{bx}{n}

\usepackage{url}
\usepackage{booktabs}
\usepackage{array}
\usepackage{arydshln}
\usepackage{multirow}
\usepackage{amsmath,amssymb,mathtools}
\usepackage{amsthm}
\usepackage{mdframed}
\usepackage{graphicx}
\usepackage{wrapfig}
\usepackage{placeins}
\usepackage{float}
\usepackage{tikz}
\usetikzlibrary{arrows.meta,positioning,fit,calc,shapes.geometric}
\usepackage{hyperref}
\iclrfinalcopy
\hypersetup{pdftitle={MirrorQuant: Learnable Householder Rotations for Low-Bit LLM Quantization},pdfauthor={Jiawen Guan, Weikang Meng, Zheng Zhang}}
\newcommand{\method}{\mbox{MirrorQuant}}
\newcommand{\cmark}{\ensuremath{\checkmark}}

\newcommand{\appref}[1]{\hyperref[#1]{Appendix~\ref*{#1}}}
\newcommand{\apptarget}[1]{}
\newcommand{\appsection}[2]{%
  \section{#1}\label{#2}}
\newcommand{\appsubsection}[2]{%
  \subsection{#1}\label{#2}}
\newcommand{\appcontentsentry}[2]{%
  \noindent\hyperref[#1]{\textbf{Appendix~\ref*{#1}.}~#2}\par}
\newcommand{\appcontentssubentry}[2]{%
  \noindent\hspace{1.5em}\hyperref[#1]{Appendix~\ref*{#1}~#2}\par}
\long\def\saveappendixppl#1\endsaveappendixppl{\gdef\appendixppl{#1}}
\long\def\saveappendixrbase#1\endsaveappendixrbase{\gdef\appendixrbase{#1}}
\long\def\saveappendixr4detail#1\endsaveappendixr4detail{\gdef\appendixr4detail{#1}}
\long\def\saveappendixablations#1\endsaveappendixablations{\gdef\appendixablations{#1}}
\long\def\saveappendixprotocol#1\endsaveappendixprotocol{\gdef\appendixprotocol{#1}}
\long\def\saveappendixgeometry#1\endsaveappendixgeometry{\gdef\appendixgeometry{#1}}
\newtheorem{proposition}{Proposition}[section]
\definecolor{stageblue}{RGB}{42,91,168}
\definecolor{stagecyan}{RGB}{32,139,153}
\definecolor{stageviolet}{RGB}{116,78,166}
\definecolor{stageorange}{RGB}{218,126,48}
\definecolor{softblue}{RGB}{235,242,252}
\definecolor{softviolet}{RGB}{243,238,250}
\definecolor{softgray}{RGB}{245,246,248}
\tikzset{
  flowbox/.style={rounded corners=3pt, draw=#1, fill=white, very thick,
    align=center, inner sep=5pt, font=\sffamily\scriptsize},
  flowarrow/.style={-{Stealth[length=2.2mm]}, very thick, draw=black!62},
  flowlabel/.style={font=\sffamily\tiny, text=black!65, align=center}
}

\title{MirrorQuant: Learnable Householder \\ Rotations for Low-Bit LLM Quantization}

\author{Jiawen Guan, Weikang Meng, Zheng Zhang\thanks{Corresponding author $\langle$\texttt{darrenzz219@gmail.com}$\rangle$}\\
SMULL Lab, Harbin Institute of Technology, Shenzhen, China\\
\texttt{g18312697212@gmail.com}\\
\texttt{zacharymengwk@gmail.com}\\
\texttt{darrenzz219@gmail.com}}

\begin{document}
\ifdefined\XeTeXversion\fi

\begingroup
\maketitle

\begin{abstract}
Orthogonal rotations have become an effective technique for low-bit LLM quantization by expressing hidden representations in more quantization-friendly bases. However, existing approaches predominantly parameterize learned rotations as dense matrices, incurring quadratic learned state and costly optimization. Their deployment efficiency largely depends on foldability: at non-foldable interfaces, dense rotations must remain on the inference path, with both quadratic storage and computation of the rotation dimension. To overcome these limitations, we propose \method{}, a unified framework for efficient and learnable rotations across Transformer interfaces. \method{} parameterizes learned rotations using short chains of Householder reflections, a construction that preserves exact orthogonality, reduces the learned state to linear in the rotation dimension for fixed chain depth, and enables learnable log-linear online execution without materializing dense rotation matrices. We further introduce projection-guided learning, which complements representation reconstruction by penalizing quantization distortion after the immediate downstream linear projection. Experiments across 23 matched settings spanning model families, scales, and low-bit configurations demonstrate accuracy and efficiency gains. \method{} improves 0-shot$_9$ accuracy over DartQuant in every setting, with gains up to $1.81\%$, while its online rotation reduces prefill latency by $29.6\%$ relative to a dense implementation. \mbox{Code is available at} {\hypersetup{hidelinks}\href{https://github.com/jiawenGuan1/MirrorQuant}{\texttt{https://github.com/jiawenGuan1/MirrorQuant}}}.
\end{abstract}

\section{Introduction}
\label{sec:introduction}
\begingroup
\setlength{\textfloatsep}{13pt plus 2pt minus 1pt}
\raggedbottom
Large language models (LLMs) have demonstrated remarkable capabilities across a wide range of language and reasoning tasks \citep{touvron2023llama2,dubey2024llama3,qwen2024qwen25}, yet their substantial storage and computational demands remain major obstacles to efficient deployment. Quantization maps weights and activations to low-bit representations, reducing model storage and memory traffic while enabling efficient low-precision computation \citep{dettmers2022llmint8,xiao2023smoothquant,lin2024qserve}. It has therefore become one of the most practical techniques for compressing and deploying LLMs. However, aggressively quantizing both weights and activations often degrades performance, making it difficult to balance deployment efficiency and model quality.

Among quantization paradigms, post-training quantization (PTQ) provides a practical way to adapt pretrained models to low precision using only a small calibration set, without full-model retraining \citep{frantar2022gptq,xiao2023smoothquant,shao2024omniquant}. However, low-bit weight--activation PTQ remains challenging. Highly non-uniform activation distributions and salient outliers can substantially enlarge the quantization range, leaving most values coarsely represented at limited precision \citep{dettmers2022llmint8,xiao2023smoothquant}. To mitigate this issue, recent methods introduce function-preserving transformations that reshape intermediate representations into forms that are more amenable to quantization. Orthogonal rotations are a representative choice: they redistribute activation magnitudes across channels while preserving the full-precision function through corresponding transformations of the weights. At foldable interfaces, these rotations can be absorbed into adjacent weights and therefore incur no additional inference-time overhead.

Early rotation-based PTQ methods for quantizing large language models primarily used fixed fast transforms. QuIP and QuIP\# \citep{chee2023quip,tseng2024quipsharp} use randomized incoherence processing for weight quantization, while QuaRot \citep{ashkboos2024quarot} applies randomized Hadamard rotations across residual, attention, MLP, and KV-cache interfaces. Later work advanced both rotation structures and optimization. DuQuant \citep{lin2024duquant} combines blockwise rotations with permutations, ParoQuant \citep{liang2025paroquant} learns lightweight Givens rotations with channel-wise scaling, and DFRot \citep{xiang2025dfrot} refines rotations using an activation-weighted objective. RUQuant \citep{liu2026ruquant} and HARP \citep{zagitov2026harp} construct learnable rotations from compact orthogonal factors. Among dense learned-rotation methods, SpinQuant \citep{liu2024spinquant} performs end-to-end quantization-aware optimization, OSTQuant \citep{hu2025ostquant} jointly optimizes rotations and scaling, and DartQuant \citep{shao2025dartquant} improves calibration efficiency through distribution-driven local learning. Within this line, dense rotations are learned mainly at foldable interfaces, whereas online interfaces retain fixed fast transforms.

This division reflects a central efficiency trade-off in model-specific rotation learning. A learned rotation $R$ can adapt the representation basis to the model and quantizer, thereby mitigating the effect of activation outliers more effectively than a fixed transform. Existing methods, however, typically obtain this adaptability by parameterizing $R$ as a dense matrix. During calibration, dense $R$ requires quadratic learned state and costly full-matrix optimization, leading to the trade-off among quantization error, training throughput, and peak GPU memory shown in Figure~\ref{fig:intro_motivation}(a). At deployment, whether the learned transform incurs additional inference cost depends on foldability. A foldable $R$ can be absorbed into adjacent weights, whereas at an online interface, its activation-side transform must remain on the inference path. As shown in Figure~\ref{fig:intro_motivation}(b), deploying a dense learned $R$ online incurs quadratic state and computation, making model-specific online rotations impractical. Beyond efficiency, existing objectives either optimize aggregate model behavior or match local representations and distributions, without explicitly distinguishing quantization errors by how they are transformed by the subsequent linear projection. Errors of similar magnitude in representation space may therefore affect downstream computation very differently.

\begin{figure}[t]
    \centering
    \includegraphics[width=0.9\textwidth]{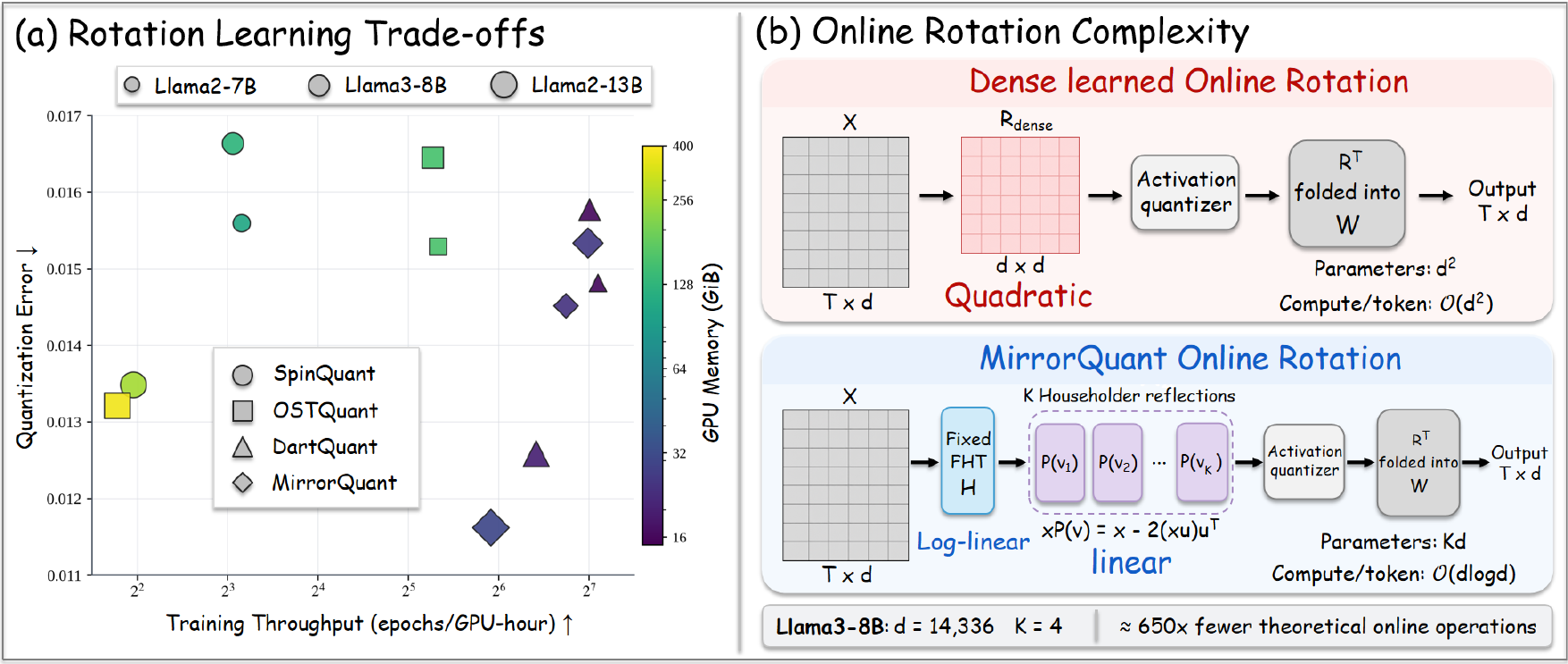}
    \caption{\textbf{Efficient rotation learning and online execution.} (a) Trade-offs in quantization error, training throughput, and peak GPU memory under W4A4KV4 across three model scales. (b) Compared with an explicit dense online realization, the fixed Hadamard transform with $K$ Householder reflections requires about $650\times$ fewer theoretical rotation operations on Llama-3-8B ($K=4$).}
    \label{fig:intro_motivation}
\end{figure}

Motivated by these limitations, we propose \method{}, an efficient framework that combines a compact Householder parameterization with projection-guided learning. Instead of optimizing a dense matrix, \method{} represents each learnable rotation as a fixed orthogonal base followed by a short chain of $K$ Householder reflections, with only the $K$ Householder vectors optimized during calibration. Because the base and every reflection are orthogonal, their product remains exactly orthogonal. This construction reduces the number of learnable parameters from $\mathcal{O}(d^2)$ to $\mathcal{O}(Kd)$, which scales linearly with the rotation dimension $d$ for fixed $K$. Within the standard four-rotation placement, the same formulation accommodates both foldable and online rotations. At foldable interfaces, the compact parameterization reduces calibration cost relative to dense optimization, and the learned rotation is subsequently absorbed into adjacent weights. At an online interface, combining a fast Hadamard base with the learned Householder chain yields a model-specific rotation with $\mathcal{O}(d\log d)$ online computation for fixed $K$, instead of the $\mathcal{O}(d^2)$ cost of a dense learned rotation. Because this compact family has limited adaptation capacity, its Householder budget should prioritize errors that matter most to downstream computation instead of treating directions equally. Accordingly, \method{} combines full-space representation reconstruction with interface-specific projection guidance: the former preserves the overall representation, while the latter prioritizes quantization errors according to their effects after the subsequent linear projection.

Extensive experiments across model families, parameter scales, and low-bit weight--activation--KV-cache configurations demonstrate the effectiveness of \method{}. Across all 23 matched settings, including three Llama-3-70B settings using a fixed DartQuant-derived $R_1$ base, \method{} improves 0-shot$_9$ accuracy over DartQuant in every comparison, with gains up to $1.81\%$. On Llama-3-8B, the learned online rotation improves 0-shot$_9$ accuracy from $62.34$ to $62.60$ over the fixed FHT while adding only $4.3\%$ prefill and $1.0\%$ decode latency in the depth benchmark. 
Fusing the non-foldable rotation with activation quantization yields up to a $12.3\times$ operator-level prefill speedup over learned dense rotation (\appref{app:supp_online}).

\endgroup

\section{Preliminaries}
In this section, we introduce the notation and background needed to describe our method. Let $X\in\mathbb{R}^{T\times d}$ denote an activation matrix whose rows are token representations, and let $W\in\mathbb{R}^{d\times m}$ denote the linear map that consumes $X$.

\subsection{Post-training quantization (PTQ)}
Let $f(\cdot;\Theta)$ be a pretrained full-precision network. Post-training quantization (PTQ) determines low-bit quantization parameters from a small calibration set while keeping the pretrained weights fixed. For symmetric uniform quantization, each quantization group $g$ uses a scale $s_g>0$:
\begin{equation}
\mathcal{Q}_{s_g}(x)
=
s_g\,
\operatorname{clip}\!\left(
\operatorname{round}(x/s_g),
q_{\min},
q_{\max}
\right),
\end{equation}
where $q_{\min}$ and $q_{\max}$ are determined by the bit-width. We write $\mathcal{Q}$ when the quantization grid is fixed or its specific parameters are irrelevant. A central challenge in joint weight--activation quantization is that activation outliers can enlarge the scale required by a group, thereby increasing the rounding error for its non-outlier coordinates.

\subsection{Orthogonal Rotations for Quantization}
For an orthogonal matrix $R\in\mathbb{R}^{d\times d}$ satisfying $R^\top R=I$, a linear projection is unchanged in full precision:
\begin{equation}
XW=(XR)(R^\top W).
\end{equation}

Thus, $R$ can redistribute the coordinates of $X$ before quantization, while $R^\top$ can be absorbed into the following linear weight whenever the network structure permits. This property allows rotation-based PTQ methods to reduce the impact of activation outliers on quantization without changing the original full-precision function.

Quantization, however, breaks this exact equivalence. After rotating and quantizing $X$, we map the quantized representation back to the original basis, $\widehat{X}_R = \mathcal{Q}(XR)R^\top$,
and define the resulting representation error as $E_R(X)=\widehat{X}_R-X$.
For a following linear projection $W$, the induced output error is
\begin{equation}
\widehat{X}_R W-XW = E_R(X)W.
\end{equation}
These two errors capture different aspects of quantization. The reconstruction error, $\|E_R(X)\|_F^2$, treats all representation directions equally, whereas the error after the following projection, $\|E_R(X)W\|_F^2$, weights different error directions according to $WW^\top$:
\begin{align}
\|E_R(X)\|_F^2&=\operatorname{tr}\!\left(E_R(X)^\top E_R(X)\right),\\
\|E_R(X)W\|_F^2&=\operatorname{tr}\!\left(E_R(X)^\top E_R(X)WW^\top\right).
\end{align}
The two objectives are therefore equivalent for every error matrix only in a special case.
\begin{mdframed}[
  backgroundcolor=gray!7,
  linecolor=black,
  linewidth=0.7pt,
  roundcorner=0pt,
  innertopmargin=4pt,
  innerbottommargin=4pt,
  innerleftmargin=6pt,
  innerrightmargin=6pt,
  skipabove=5pt,
  skipbelow=5pt,
  nobreak=true]
\begin{proposition}[Reconstruction-projection equivalence]
\label{prop:metric_equivalence}
For a fixed linear operator $W$, there exists $c\geq0$ such that
\begin{equation}
\lVert EW\rVert_F^2=c\lVert E\rVert_F^2
\quad\text{for every }E\in\mathbb{R}^{T\times d}
\quad\Longleftrightarrow\quad
WW^\top=cI_d.
\label{eq:metric_equivalence}
\end{equation}
\end{proposition}
\end{mdframed}

Hence, minimizing reconstruction error alone does not generally minimize the error seen by the following projection. This distinction motivates our learning objective: we preserve the complete intermediate representation while also accounting for the error transmitted to the next linear projection when such a projection is explicitly available. The proof is provided in Appendix~\ref{app:outputmetric}.

For later use, we define the normalized reconstruction and projection errors as
\begin{align}
    \mathcal{L}_{\mathrm{ref}}(X;R)=\frac{\|E_R(X)\|_F^2}{\|X\|_F^2+\epsilon},~~~\mathcal{L}_{\mathrm{proj}}(X;R,W)=\frac{\|E_R(X)W\|_F^2}{\|XW\|_F^2+\epsilon},
\end{align}
where $\epsilon$=1e-6. The first measures how much the quantized rotation changes the representation itself, while the second measures how much of that error is passed through the following linear projection.

\subsection{Rotation Placement and Deployment Constraint}

We adopt the four rotation sites of prior learned-rotation PTQ methods~\citep{liu2024spinquant,shao2025dartquant}. \method{} retains these sites while redesigning learned-rotation parameterization and optimization. As shown in Fig.~\ref{fig:mainfig}, $R_1$ changes the residual-stream basis, $R_2$ rotates the attention context before the output projection, $R_3$ applies a fixed normalized Hadamard transform to queries and keys, and $R_4$ rotates gated-MLP activations between the elementwise product and the down projection.

The key deployment distinction is that $R_1$ and $R_2$ are foldable, whereas the activation-side $R_4$ is not. After learning, $R_1$ and $R_2$ can be absorbed into adjacent linear weights, requiring no separate online rotation. Because $R_4$ follows the gated MLP's elementwise product, its forward transform cannot be absorbed into the preceding gate and up projections. Its transpose $R_4^\top$ can be folded into $W_{\mathrm{down}}$, but $R_4$ itself must still be applied during inference. Thus, a dense learned $R_4$ would require $\mathcal{O}(d_f^2)$ additional rotation state and online computation, where $d_f$ is the gated-MLP intermediate dimension. This motivates a learnable $R_4$ parameterization that remains efficient online.

\section{Method}
\label{sec:method}

\begin{figure}[t]
    \centering
    \includegraphics[width=0.9\linewidth]{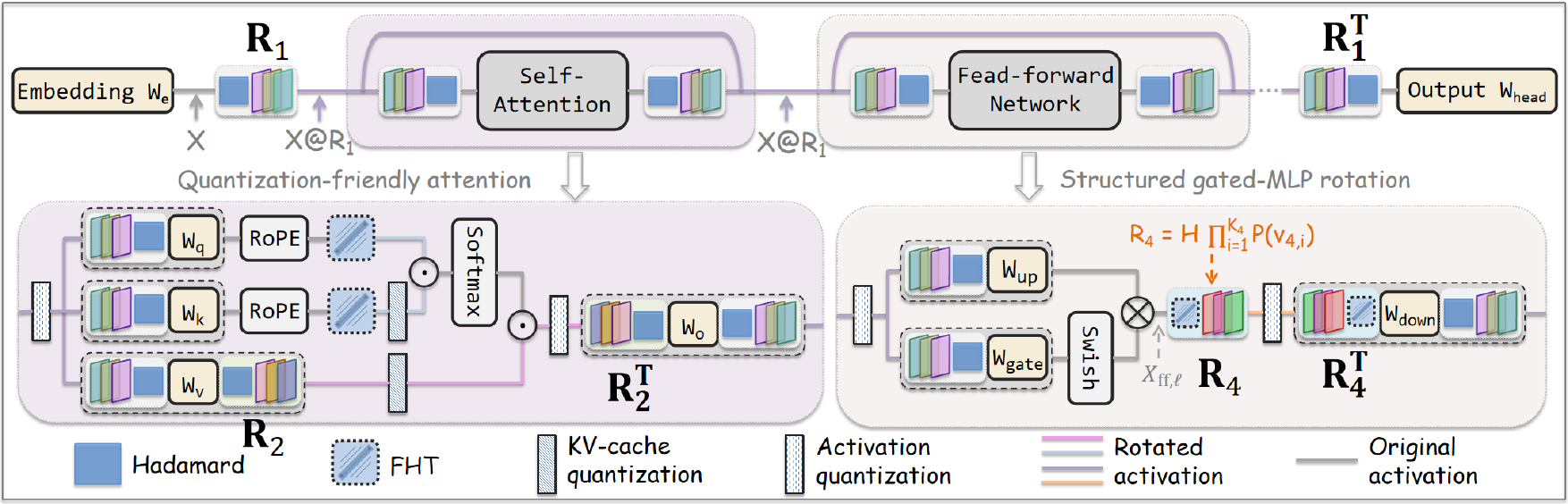}
    \caption{\textbf{Deployment of \method{} rotations across a Transformer block.}
    $R_1$ defines the residual-stream basis, $R_{2,\ell}$ rotates the attention
    context immediately before the output projection, and $R_3$ applies a fixed normalized Hadamard transform to the query/key paths. These transforms are
    either folded into adjacent weights or fixed. At the gated-MLP interface,
    $R_{4,\ell}=H\prod_{i=1}^{K_4}P(\mathbf v_{4,\ell,i})$ remains on the
    activation path, while $R_{4,\ell}^{\top}$ is folded into the effective down-projection weight.}
    \label{fig:mainfig}
\end{figure}

Building on the deployment asymmetry described above, \method{} combines a compact Householder parameterization with projection-guided progressive learning. Householder chains enable efficient rotation learning and online execution without dense learned matrices, while projection guidance prioritizes errors according to their distortion after the immediate downstream linear projection. We first learn and freeze the foldable $R_1$ and $R_2$, then learn the online $R_4$ from gated-MLP states regenerated under the resulting upstream activation-quantization configuration.

\subsection{Efficient Learnable Rotations via Householder Chains}
We first address the parameterization challenge caused by this deployment asymmetry. As established above, $R_1$ and $R_2$ can be folded into adjacent linear weights after calibration, while $R_3$ remains fixed. In contrast, $R_4$ follows the element-wise product in the gated MLP and cannot be fully folded, leaving an activation-side rotation at inference. A dense $R_4$ therefore incurs quadratic storage and computation, directly offsetting the efficiency gains of low-bit quantization.

\textbf{Single Householder Reflection.} To avoid this quadratic cost, we start from a fixed orthogonal base and augment it with a short learnable Householder chain. We begin with a single Householder reflection. For a nonzero vector $v\in\mathbb{R}^{d}$, let
\begin{equation}
u=\frac{v}{\|v\|_2},
\qquad
P(v)=I-2uu^\top .
\label{eq:householder}
\end{equation}
Since $P(v)^\top P(v)=I$, the reflection is exactly orthogonal. Although $P(v)$ is a dense $d\times d$ matrix if explicitly formed, neither the matrix nor its product with an activation needs to be materialized. For a row vector $x\in\mathbb{R}^{1\times d}$,
\begin{equation}
xP(v)
=
x-2x(uu^\top)
=
x-2(xu)u^\top .
\end{equation}
The last equality follows from \textit{associativity of matrix multiplication}. \textbf{Consequently, the reflection requires only $\mathcal{O}(d)$ computation.} It requires storing only one length-$d$ Householder vector, reducing the learned state from quadratic for a dense rotation to linear.

A single Householder reflection is determined by one direction and represents a reflection across a single hyperplane. Although it provides exact orthogonality with linear storage and computation, it represents only a restricted subset of orthogonal transformations. This motivates composing multiple reflections to increase the capacity of the learned rotation while retaining the same efficient structure. Each additional reflection introduces only one length-$d$ vector and $\mathcal{O}(d)$ computation.

\textbf{From a Single Reflection to a Householder Chain.} We define a depth-$K$ Householder chain as
$
R_{\mathrm{hh}}
=
\prod_{i=1}^{K}P(v_i).
$
The product is never explicitly materialized. Instead, the reflections are applied sequentially:
\begin{equation}
x_0=x,
\qquad
x_i
=
x_{i-1}-2(x_{i-1}u_i)u_i^\top,
\quad i=1,\ldots,K .
\end{equation}
This preserves the same computational advantage for the full chain: storing $K$ Householder vectors requires $\mathcal{O}(Kd)$ learned state, and applying the chain requires $\mathcal{O}(Kd)$ computation. Since every factor is orthogonal, their product is also exactly orthogonal.

We construct the rotation as the composition of a fixed orthogonal base $B$ and the Householder chain:
\begin{equation}
R = BR_{\mathrm{hh}} =
B\prod_{i=1}^{K}P(v_i).
\end{equation}
For fixed $B$ and depth $K$, the corresponding compact rotation family is
\begin{equation}
\mathcal{H}_K(B)
=
\left\{
B\prod_{i=1}^{K}P(v_i)
\;:\;
v_i\in\mathbb{R}^d\setminus\{0\}
\right\}.
\end{equation}
Here, the fixed base provides the initial orthogonal transformation, while the Householder chain introduces a model-specific learnable correction without requiring a dense learned matrix. For the online MLP rotation, we use a Hadamard transform as the base,
\begin{equation}
R_4=H\prod_{i=1}^{K_4}P(v_{4,i}).
\end{equation}
The Hadamard transform costs $\mathcal{O}(d_f\log d_f)$, while the learned reflections cost $\mathcal{O}(K_4d_f)$. Since $K_4$ is a fixed small depth independent of $d_f$, the total online complexity satisfies
\begin{equation}
\mathcal{O}(d_f\log d_f+K_4d_f)
=
\mathcal{O}(d_f\log d_f).
\label{eq:r4_online_complexity}
\end{equation}
The resulting rotation therefore requires $\mathcal{O}(K_4d_f)$ learned state and $\mathcal{O}(d_f\log d_f)$ online computation, compared with the $\mathcal{O}(d_f^2)$ storage and computation required by a dense $R_4$.

The same parameterization also benefits the foldable $R_1$ and $R_2$. Although these rotations introduce no additional matrix multiplication after deployment, learning them as dense matrices still requires $\mathcal{O}(d^2)$ calibration parameters together with their gradients and optimizer states. We therefore use the same Householder parameterization for $R_1$ and $R_2$, reducing their learnable state to $\mathcal{O}(Kd)$ during calibration while preserving exact orthogonality. $R_3$ remains fixed. The number of reflections $K$ directly controls the additional learned state and, for $R_4$, the online computation.

Finally, we initialize the Householder chain close to the identity so that the full rotation starts near its fixed base $B$. Simply shrinking $v$ does not achieve this because $P(\alpha v)=P(v)$ for any nonzero scalar $\alpha$. We therefore initialize consecutive reflections as nearly canceling pairs. For unit vectors $u_j$ and $z_j$ satisfying $z_j\perp u_j$, the two normals are initialized as $u_j$ and ${(u_j+\delta z_j})/{\|u_j+\delta z_j\|_2}$,
with $\delta=10^{-3}$. Identical normals cancel exactly, since $P(u_j)P(u_j)=I$, while the small perturbation keeps the chain close to, but not exactly at, the identity.

\subsection{Projection-Guided Learning}
The compact Householder parameterization reduces learning and deployment costs; with a fixed reflection budget, its learnable capacity should be directed toward errors that matter most downstream. Representation reconstruction is a natural objective, yet it treats all error directions equally. As shown by Proposition~\ref{prop:metric_equivalence}, reconstruction and projection errors are generally inequivalent, so representation errors of similar magnitude can have substantially different effects after the following linear projection. We therefore combine full-space representation reconstruction with interface-specific projection guidance whenever an explicit linear consumer is available.

We optimize the rotations in two stages, as illustrated in Fig.~\ref{fig:pipeline_learning}. Stage I learns the foldable $R_1$ and $R_2$ from full-precision references. After fixing these rotations, we enable the upstream activation quantizers and regenerate the gated-MLP states used to learn $R_4$ in Stage II. This aligns the $R_4$ calibration inputs with the upstream rotation and activation-quantization configuration.

\noindent\textbf{Stage I: Learning the Foldable Rotations.}
Although $R_1$ and $R_{2,\ell}$ act at different interfaces, Stage I learns both with a unified reconstruction-and-projection objective. We represent each cached sample as $(X,g,W)$, where $g\in\{0,1\}$ controls projection guidance. When $g=1$, $W$ denotes the corresponding linear consumer; when $g=0$, the projection term is disabled. Given a reference set $\mathcal{D}$, a fixed base $B$, a reflection depth $K$, and a loss weight $\lambda$, we solve
\begin{equation}
R^\star
=
\arg\min_{R\in\mathcal{H}_{K}(B)}
\mathbb{E}_{(X,g,W)\sim\mathcal{D}}
\left[
\mathcal{L}_{\mathrm{ref}}(X;R)
+
\lambda g\,
\mathcal{L}_{\mathrm{proj}}(X;R,W)
\right].
\label{eq:stage1_objective}
\end{equation}
For $R_1$, the reference set $\mathcal{D}_1$ collects full-precision residual-stream inputs to self-attention and gated-MLP sublayers across layers. Every sample contributes to $\mathcal{L}_{\mathrm{ref}}$; a self-attention sample at layer $\ell$ additionally uses $g=1$ and $W=W_{v,\ell}$, whereas a gated-MLP sample uses $g=0$.

For each $R_{2,\ell}$, the reference set $\mathcal{D}_{2,\ell}$ contains full-precision attention contexts immediately before $W_{o,\ell}$. Every sample uses $g=1$ and $W=W_{o,\ell}$, guiding $R_{2,\ell}$ by the error delivered to the output projection. Each rotation is optimized independently by updating only its Householder vectors; model weights, fixed bases, cached references, and quantizer parameters remain unchanged. For grouped-query attention, we use the head-balanced objective described in Appendix~\ref{app:cacheconstruction}.

\begin{figure}[t]
    \centering
    \includegraphics[width=\textwidth]{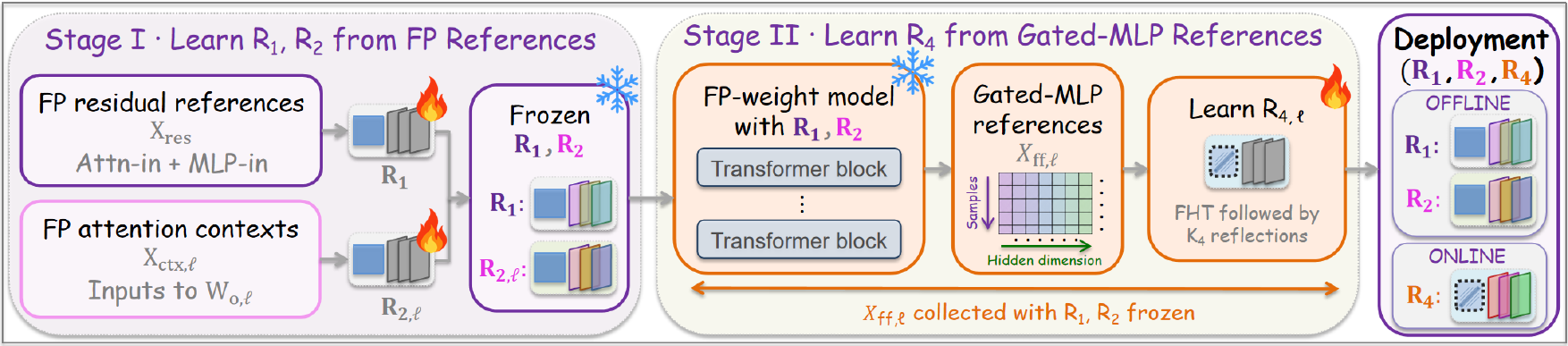}
    \caption{
    \textbf{Progressive learning of \method{} rotations.}
    Stage I learns the shared $R_1$ from full-precision residual-stream references and each layer-wise $R_{2,\ell}$ from attention contexts. After fixing $R_1$ and $R_2$, we enable the corresponding upstream activation quantizers and regenerate the gated-MLP states for Stage II. At deployment, $R_1$ and $R_2$ are folded offline, while the Hadamard transform and $K_4$ Householder reflections remain online.
    }
    \label{fig:pipeline_learning}
\end{figure}

\noindent\textbf{Stage II: Learning the Online MLP Rotation.} With $R_1$ and $R_2$ fixed, we enable activation quantization at the corresponding upstream interfaces and rerun the calibration data to obtain
\begin{equation}
X_{\mathrm{ff},\ell}
=
\operatorname{SiLU}(X_\ell W_{\mathrm{gate},\ell})
\odot
(X_\ell W_{\mathrm{up},\ell}),
\label{eq:gated_mlp_cache}
\end{equation}
where $X_\ell$ is the gated-MLP input produced by the fixed Stage-I rotation-and-quantization configuration. We collect these states in $\mathcal{D}_{\mathrm{ff},\ell}$ and learn each $R_{4,\ell}$ independently.

At this interface, the down projection is the immediate linear consumer and provides a local measure of how representation errors enter the block output. After folding the Stage-I residual rotation, let $\widetilde{W}_{\mathrm{down},\ell}=W_{\mathrm{down},\ell}R_1$ denote the full-precision effective down-projection weight, with $\widetilde{W}_{\mathrm{down},\ell}=U_\ell\Sigma_\ell V_\ell^\top$. The resulting projection error can be expressed as
\begin{equation}
\left\lVert
E_R(X_{\mathrm{ff},\ell})\widetilde{W}_{\mathrm{down},\ell}
\right\rVert_F^2
=
\sum_i \sigma_{\ell,i}^2
\left\lVert
E_R(X_{\mathrm{ff},\ell})\mathbf{u}_{\ell,i}
\right\rVert_2^2,
\label{eq:r4_spectral_decomposition}
\end{equation}
where $\mathbf{u}_{\ell,i}$ and $\sigma_{\ell,i}$ are the corresponding left singular vector and singular value. Thus, the down projection assigns greater importance to errors along directions with larger singular values.

To reduce the cost of evaluating the full projection metric, we retain the leading $r$ singular components and define $G_\ell=U_{\ell,1:r}\Sigma_{\ell,1:r}$. This factor is used only during calibration and does not enter the deployed model. Because $G_\ell$ covers only a subspace of the gated-MLP representation, we complement the projected error with full-space reconstruction and optimize
\begin{equation}
R_{4,\ell}^{\star}
=
\arg\min_{R\in\mathcal{H}_{K_4}(H)}
\mathbb{E}_{X\sim\mathcal{D}_{\mathrm{ff},\ell}}
\left[
\left\lVert E_R(X)G_\ell\right\rVert_F^2
+
\lambda_{\mathrm{act}}
\left\lVert E_R(X)\right\rVert_F^2
\right].
\label{eq:r4objectivemain}
\end{equation}
The first term prioritizes errors along the leading projection-sensitive directions, while the second constrains the complete representation. Appendix~\ref{app:outputmetric} analyzes the term omitted by the fixed-rank approximation, and Appendix~\ref{app:impldetails} provides the optimization settings. 
\appref{app:supp_objectives} compares reconstruction targets and tests how this local error relates to final-logit error.

\noindent\textbf{Deployment.} At deployment, the learned $R_1$ and $R_2$ are folded into adjacent weights, while $R_3$ remains a fixed normalized Hadamard transform on the query--key path. At the gated-MLP interface, the final down-projection weight is $\widehat{W}_{\mathrm{down},\ell}=R_{4,\ell}^{\top}\widetilde{W}_{\mathrm{down},\ell}$, while the activation-side $R_{4,\ell}$ is executed as an FHT followed by $K_4$ Householder reflections. Thus, among the learned rotations, only $R_4$ remains online, and \method{} avoids evaluating any dense learned rotation during inference.

\raggedbottom
\setlength{\belowcaptionskip}{11pt}
\setlength{\abovecaptionskip}{0pt}
\setlength{\textfloatsep}{11pt plus 2pt minus 1pt}
\setlength{\floatsep}{11pt plus 1pt minus 1pt}
\setlength{\intextsep}{10pt plus 1pt minus 1pt}
\section{Experiments}
\label{sec:experiments}

\paragraph{Models and tasks.}
We evaluate Llama-2-7B/13B/70B, Llama-3-8B/70B, and Qwen2.5-1.5B/\allowbreak 3B/\allowbreak 7B/\allowbreak 14B, covering two model families and scales from 1.5B to 70B parameters. We report perplexity (PPL) on WikiText-2, Penn Treebank (PTB), and C4, together with zero-shot accuracy on WinoGrande, SocialIQA, PIQA, OpenBookQA, LAMBADA, HellaSwag, ARC-Easy, ARC-Challenge, and MMLU. The arithmetic mean across these nine tasks is denoted 0-shot$_9$. Evaluation details and dataset references are provided in \appref{app:evaluationprotocol}.

\paragraph{Baselines and implementation.}
We compare \method{} with conventional PTQ baselines, including RTN, SmoothQuant, and GPTQ, as well as rotation-based methods, including QuaRot, SpinQuant, OSTQuant, and DartQuant. DartQuant serves as the primary matched baseline because \method{} retains its rotation placement and quantization protocol. We evaluate three low-bit configurations: W4A4KV4, W4A4KV16, and W4A8KV16, where W, A, and KV denote the weight, activation, and KV-cache bit widths. For controlled comparison, all data-driven methods use the same 128 WikiText-2 sequences of length 2048, with quantizers, clipping rules, group sizes, tokenizers, and evaluation code matched across methods. Implementation details appear in \appref{app:impldetails}.

\begin{table}[t]
\caption{\textbf{Main results on Llama-2 and Llama-3. }PPL is the arithmetic mean over WikiText-2, PTB, and C4; 0-shot$_9$ is the mean accuracy (\%) over nine tasks. Best and second-best quantized results in each matched setting are shown in bold and underlined, respectively.}
\label{tab:mainresults}
\centering
\scriptsize
\setlength{\tabcolsep}{2.3pt}
\renewcommand{\arraystretch}{1.17}
\resizebox{\textwidth}{!}{%
\begin{tabular}{@{}cc*{10}{c}@{}}
\toprule
\multirow[c]{2}{*}{\shortstack[c]{Bits\\(W-A-KV)}} & \multirow[c]{2}{*}{Method} & \multicolumn{2}{c}{Llama-2-7B} & \multicolumn{2}{c}{Llama-2-13B} & \multicolumn{2}{c}{Llama-2-70B} & \multicolumn{2}{c}{Llama-3-8B} & \multicolumn{2}{c}{Llama-3-70B}\\
\cmidrule(lr){3-4}
\cmidrule(lr){5-6}
\cmidrule(lr){7-8}
\cmidrule(lr){9-10}
\cmidrule(lr){11-12}
& & PPL $\downarrow$ & 0-shot$_9$ $\uparrow$ & PPL $\downarrow$ & 0-shot$_9$ $\uparrow$ & PPL $\downarrow$ & 0-shot$_9$ $\uparrow$ & PPL $\downarrow$ & 0-shot$_9$ $\uparrow$ & PPL $\downarrow$ & 0-shot$_9$ $\uparrow$\\
\midrule
16-16-16 & Full precision & 16.88 & 61.16 & 20.85 & 64.28 & 11.09 & 69.53 & 8.92 & 66.04 & 6.19 & 72.70\\
\midrule
\multirow[c]{8}{*}{4-4-4} & RTN & 3070.58 & 29.47 & 1989.04 & 28.96 & 2073.27 & 29.25 & 397.61 & 30.80 & 405.67 & 30.66\\
 & SmoothQuant & 9978.11 & 29.39 & 1957.88 & 28.62 & 1823.00 & 29.64 & 745.14 & 29.87 & 398.43 & 30.14\\
 & GPTQ & 11615.20 & 29.95 & 2151.95 & 29.47 & 1925.89 & 28.90 & 740.99 & 29.74 & 382.05 & 30.27\\
 & QuaRot & 30.06 & 56.31 & 25.77 & 60.01 & 11.81 & 67.18 & 12.91 & 56.35 & 12.55 & 58.94\\
 & SpinQuant & 23.60 & 56.50 & 24.05 & 61.02 & 11.94 & 67.44 & 11.64 & 60.09 & 10.18 & 64.76\\
 & OSTQuant & 20.44 & 57.25 & 23.56 & \underline{61.91} & 11.67 & 68.11 & 11.04 & 61.06 & \underline{8.09} & 67.84\\
 & DartQuant & \underline{19.82} & \underline{58.04} & \underline{23.51} & 61.82 & \underline{11.59} & \underline{68.33} & \underline{10.88} & \underline{61.60} & 8.37 & \underline{68.35}\\
\rowcolor{softviolet}
\cellcolor{white}
 & \textbf{\method{}} & \textbf{19.43} & \textbf{58.58} & \textbf{22.81} & \textbf{62.79} & \textbf{11.54} & \textbf{68.71} & \textbf{10.79} & \textbf{62.60} & \textbf{8.04} & \textbf{69.21}\\
\midrule
\multirow[c]{8}{*}{4-4-16} & RTN & 2735.48 & 29.63 & 2140.10 & 29.58 & 2041.80 & 29.06 & 344.30 & 30.13 & 388.92 & 30.23\\
 & SmoothQuant & 11447.59 & 29.83 & 2422.87 & 29.30 & 1616.87 & 29.36 & 604.37 & 29.50 & 420.92 & 30.91\\
 & GPTQ & 11302.87 & 29.80 & 2732.73 & 29.54 & 1779.99 & 29.00 & 625.94 & 29.69 & 388.89 & 30.61\\
 & QuaRot & 20.76 & 56.99 & 24.82 & 61.12 & 11.68 & 67.25 & 12.11 & 58.20 & 12.09 & 59.78\\
 & SpinQuant & 21.29 & 54.67 & 24.21 & 60.12 & \underline{11.55} & 67.71 & 11.47 & 60.83 & 9.63 & 66.06\\
 & OSTQuant & 19.86 & 57.97 & \underline{23.34} & 61.97 & 11.98 & \underline{68.29} & 10.72 & \underline{62.37} & \underline{7.98} & 68.03\\
 & DartQuant & \underline{19.16} & \underline{58.16} & 23.35 & \underline{62.01} & \underline{11.55} & 68.18 & \underline{10.68} & 61.90 & 8.25 & \underline{68.92}\\
\rowcolor{softviolet}
\cellcolor{white}
 & \textbf{\method{}} & \textbf{18.81} & \textbf{58.92} & \textbf{22.57} & \textbf{62.86} & \textbf{11.49} & \textbf{68.70} & \textbf{10.57} & \textbf{62.78} & \textbf{7.94} & \textbf{70.15}\\
\midrule
\multirow[c]{8}{*}{4-8-16} & RTN & 20.40 & 58.43 & 24.77 & 62.00 & 11.65 & 68.13 & 10.96 & 62.65 & 7.53 & 69.27\\
 & SmoothQuant & 3177.09 & 59.00 & 23.97 & 62.53 & 11.83 & 67.69 & 11.79 & 61.65 & 7.33 & 70.40\\
 & GPTQ & 3946.93 & 58.82 & 23.15 & 62.50 & 11.90 & 67.41 & 11.47 & 62.35 & 7.31 & 70.50\\
 & QuaRot & 17.97 & 59.72 & 21.87 & 63.10 & 11.20 & 69.20 & 9.59 & 64.79 & 6.92 & 70.85\\
 & SpinQuant & \underline{17.39} & \textbf{60.63} & \underline{21.80} & \underline{63.77} & 11.30 & 69.39 & 9.51 & 64.89 & 6.69 & 71.76\\
 & OSTQuant & 17.85 & 60.38 & 21.92 & 63.67 & 11.29 & 69.49 & 9.52 & 64.66 & 6.68 & 71.78\\
 & DartQuant & 17.84 & 59.85 & 21.85 & 63.68 & \underline{11.19} & \underline{69.54} & \underline{9.50} & \underline{65.12} & \underline{6.67} & \underline{71.99}\\
\rowcolor{softviolet}
\cellcolor{white}
 & \textbf{\method{}} & \textbf{17.29} & \underline{60.58} & \textbf{21.24} & \textbf{63.79} & \textbf{11.14} & \textbf{69.57} & \textbf{9.49} & \textbf{65.22} & \textbf{6.64} & \textbf{72.21}\\
\bottomrule
\end{tabular}%
}
\end{table}

\begin{table}[!t]
\caption{\textbf{Cross-family evaluation on Qwen2.5 base models.} We report perplexity (PPL; lower is better) and nine-task zero-shot accuracy (0-shot$_9$; higher is better) at four model scales. Best and second-best quantized results are shown in bold and underlined, respectively.}
\label{tab:qwen25}
\centering
\scriptsize
\setlength{\tabcolsep}{2.6pt}
\renewcommand{\arraystretch}{0.94}
\resizebox{0.85\linewidth}{!}{%
\begin{tabular}{@{}cc*{8}{c}@{}}
\toprule
\multirow[c]{2}{*}{\shortstack[c]{Bits\\(W-A-KV)}} & \multirow[c]{2}{*}{Method} & \multicolumn{2}{c}{Qwen2.5-1.5B} & \multicolumn{2}{c}{Qwen2.5-3B} & \multicolumn{2}{c}{Qwen2.5-7B} & \multicolumn{2}{c}{Qwen2.5-14B}\\
\cmidrule(lr){3-4}
\cmidrule(lr){5-6}
\cmidrule(lr){7-8}
\cmidrule(lr){9-10}
& & PPL $\downarrow$ & 0-shot$_9$ $\uparrow$ & PPL $\downarrow$ & 0-shot$_9$ $\uparrow$ & PPL $\downarrow$ & 0-shot$_9$ $\uparrow$ & PPL $\downarrow$ & 0-shot$_9$ $\uparrow$\\
\midrule
16-16-16 & Full precision & 14.09 & 59.55 & 12.18 & 62.67 & 10.51 & 67.26 & 8.84 & 69.97\\
\midrule
\multirow[c]{3}{*}{4-4-16} & QuaRot & 17.48 & 51.87 & \underline{14.45} & \underline{56.86} & \underline{12.20} & 62.12 & 10.12 & 67.10\\
 & DartQuant & \underline{17.32} & \underline{52.23} & 14.53 & 56.58 & \underline{12.20} & \underline{62.48} & \underline{9.90} & \underline{67.32}\\
\rowcolor{softviolet}
\cellcolor{white}
 & \textbf{\method{}} & \textbf{16.69} & \textbf{53.75} & \textbf{14.10} & \textbf{58.39} & \textbf{11.85} & \textbf{63.50} & \textbf{9.83} & \textbf{68.25}\\
\midrule
\multirow[c]{3}{*}{4-8-16} & QuaRot & 14.82 & 57.88 & \underline{12.63} & \underline{62.13} & \textbf{10.75} & 66.27 & \underline{9.10} & \underline{69.42}\\
 & DartQuant & \underline{14.79} & \underline{58.10} & \underline{12.63} & 61.97 & \underline{10.76} & \underline{66.53} & \textbf{9.09} & 68.90\\
\rowcolor{softviolet}
\cellcolor{white}
 & \textbf{\method{}} & \textbf{14.75} & \textbf{58.21} & \textbf{12.60} & \textbf{62.14} & \textbf{10.75} & \textbf{66.67} & \underline{9.10} & \textbf{69.94}\\
\bottomrule
\end{tabular}%
}
\end{table}

\subsection{Quantization Accuracy}
\label{sec:quantization_results}

\paragraph{Model-scale evaluation.}
Table~\ref{tab:mainresults} evaluates five models from Llama-2 and Llama-3, ranging from 7B to 70B parameters, under three low-bit configurations. We use a Hadamard base for $R_1$ by default, while Llama-3-70B uses the fixed DartQuant-derived base analyzed in \appref{app:basesensitivity}. With these base choices, \method{} achieves the highest 0-shot$_9$ accuracy in 14 of 15 settings and outperforms DartQuant in every matched comparison, with gains of $0.61$ points on average and up to $1.23$ points. It also reduces mean PPL by $0.29$ on average, supporting the effectiveness of \method{} across model scales and quantization settings.
Gains are generally smaller at W4A8KV16. Appendices~\ref{app:supp_seeds} and~\ref{app:basesensitivity} report seed variability and first-run base cost.

\begin{table*}[!t]
\centering
\setlength{\belowcaptionskip}{2pt}
\centering

\begin{minipage}[t]{0.44\linewidth}
\centering
\begin{small}
\caption[Rotation-learning efficiency.]
{\textbf{Rotation-learning efficiency.} Training throughput and peak memory.}
\label{tab:training_efficiency}
\setlength{\tabcolsep}{3.0pt}
\renewcommand{\arraystretch}{1.10}

\resizebox{\linewidth}{!}{%
\begin{tabular}{cccc}
\toprule
Metric
& Method
& Llama-2-13B
& Llama-3-8B \\
\midrule

\multirow[c]{4}{*}{Throughput $\uparrow$}
& SpinQuant
& 3.88
& 8.33 \\
& OSTQuant
& 3.43
& 38.62 \\
& DartQuant
& \textbf{85.31}
& \textbf{128.57} \\
& \textbf{\method{}}
& \underline{60.23}
& \underline{126.91} \\

\midrule

\multirow[c]{4}{*}{Memory $\downarrow$}
& SpinQuant
& 256.56
& 126.68 \\
& OSTQuant
& 374.32
& 153.97 \\
& DartQuant
& \textbf{20.37}
& \textbf{16.39} \\
& \textbf{\method{}}
& \underline{30.64}
& \underline{26.68} \\

\bottomrule
\end{tabular}%
}
\end{small}
\end{minipage}%
\hfill%
\begin{minipage}[t]{0.55\linewidth}
\centering
\begin{small}
\caption[Online-rotation efficiency.]
{\textbf{Online-rotation efficiency.} Accuracy and inference cost on Llama-3-8B.}
\label{tab:measured_efficiency}
\vspace{3.7pt}

\setlength{\tabcolsep}{2.0pt}
\renewcommand{\arraystretch}{1.10}

\resizebox{\linewidth}{!}{%
\begin{tabular}{ccccccc}
\toprule
\multirow[c]{2}{*}{Online $R_4$}
& \multirow[c]{2}{*}{$K_4$}
& \multicolumn{2}{c}{Quantization Quality}
& \multicolumn{3}{c}{Inference Cost $\downarrow$} \\
\cmidrule(lr){3-4}
\cmidrule(lr){5-7}
&
& PPL $\downarrow$
& 0-shot$_9$ $\uparrow$
& Prefill
& Decode
& Memory \\

\midrule

Dense rotation
& --
& --
& --
& 835.23
& 192.60
& 18.311 \\

\midrule

Fixed FHT
& 0
& 10.83
& 62.34
& \textbf{563.64}
& \textbf{179.45}
& \textbf{17.928} \\

\midrule

\multirow[c]{3}{*}{\textbf{\method{}}}
& 2
& \underline{10.81}
& 62.41
& \underline{575.79}
& \underline{180.38}
& \underline{17.930} \\
& 4
& \textbf{10.79}
& \textbf{62.60}
& 587.85
& 181.23
& 17.933 \\
& 8
& \textbf{10.79}
& \underline{62.53}
& 616.03
& 182.46
& 17.939 \\

\bottomrule
\end{tabular}%
}
\end{small}
\end{minipage}%

\par\vspace{3.3pt}
\caption{\textbf{Task-level zero-shot accuracy (\%) on Llama-3-70B.} Best and second-best quantized results in each setting are shown in bold and underlined, respectively.}
\label{tab:l3_70b_task_main}
\centering
\scriptsize
\setlength{\tabcolsep}{3.0pt}
\renewcommand{\arraystretch}{0.82}
\resizebox{0.98\textwidth}{!}{%
\begin{tabular}{@{}*{12}{c}@{}}
\toprule
Bits & \multirow[c]{2}{*}{Method} & \multirow[c]{2}{*}{WG} & \multirow[c]{2}{*}{SIQA} & \multirow[c]{2}{*}{PIQA} & \multirow[c]{2}{*}{OBQA} & \multirow[c]{2}{*}{LAMB.} & \multirow[c]{2}{*}{HS} & \multirow[c]{2}{*}{ARC-E} & \multirow[c]{2}{*}{ARC-C} & \multirow[c]{2}{*}{MMLU} & \multirow[c]{2}{*}{Avg.}\\[-0.25ex]
(W-A-KV) & & & & & & & & & & & \\
\midrule
16-16-16 & Full precision & 80.82 & 50.61 & 84.44 & 48.40 & 79.31 & 84.99 & 85.98 & 64.25 & 75.47 & 72.70\\
\midrule
\multirow[c]{8}{*}{4-4-4} & RTN & 51.78 & 33.37 & 54.73 & 28.80 & 3.16 & 29.23 & 28.83 & 22.70 & 23.32 & 30.66\\
 & SmoothQuant & 50.51 & 34.85 & 51.14 & 27.80 & 3.07 & 29.04 & 29.00 & 22.35 & 23.52 & 30.14\\
 & GPTQ & 49.41 & 34.24 & 51.63 & 25.40 & 3.63 & 29.68 & 29.92 & 24.66 & 23.89 & 30.27\\
 & QuaRot & 66.85 & 43.35 & 77.04 & 41.00 & 66.50 & 70.47 & 72.01 & 46.76 & 46.45 & 58.94\\
 & SpinQuant & 73.80 & 43.81 & 79.38 & 43.40 & 72.56 & 81.20 & 76.81 & 54.10 & 57.81 & 64.76\\
 & OSTQuant & 73.48 & 45.55 & \underline{81.99} & 45.40 & 75.78 & \textbf{83.06} & 80.05 & \underline{56.31} & \textbf{68.97} & 67.84\\
 & DartQuant & \textbf{77.35} & \underline{47.75} & 81.94 & \underline{46.20} & \textbf{76.31} & 82.22 & \underline{80.35} & 55.80 & \underline{67.23} & \underline{68.35}\\
\rowcolor{softviolet}
\cellcolor{white} & \textbf{\method{}} & \underline{76.95} & \textbf{48.11} & \textbf{82.70} & \textbf{46.80} & \underline{75.96} & \underline{82.44} & \textbf{83.25} & \textbf{59.64} & 67.02 & \textbf{69.21}\\
\midrule
\multirow[c]{8}{*}{4-4-16} & RTN & 49.88 & 33.06 & 53.37 & 26.60 & 3.43 & 29.26 & 29.84 & 23.04 & 23.63 & 30.23\\
 & SmoothQuant & 52.57 & 33.78 & 52.18 & 27.00 & 4.31 & 29.16 & 32.07 & 23.46 & 23.65 & 30.91\\
 & GPTQ & 51.54 & 33.98 & 52.83 & 27.00 & 3.96 & 29.43 & 29.63 & 23.55 & 23.54 & 30.61\\
 & QuaRot & 68.51 & 45.04 & 77.75 & 41.00 & 67.49 & 71.79 & 72.53 & 46.93 & 46.97 & 59.78\\
 & SpinQuant & 73.56 & 44.52 & 79.54 & \underline{46.00} & 74.13 & 81.00 & 79.42 & 56.23 & 60.13 & 66.06\\
 & OSTQuant & 73.64 & 46.32 & 81.56 & 45.40 & 75.61 & \textbf{83.19} & 80.13 & 57.17 & \textbf{69.29} & 68.03\\
 & DartQuant & \underline{75.77} & \underline{47.75} & \textbf{82.97} & 45.80 & \underline{76.50} & 82.41 & \underline{81.44} & \underline{58.45} & \underline{69.19} & \underline{68.92}\\
\rowcolor{softviolet}
\cellcolor{white} & \textbf{\method{}} & \textbf{77.82} & \textbf{48.11} & \underline{82.21} & \textbf{48.60} & \textbf{77.43} & \underline{82.92} & \textbf{85.02} & \textbf{60.84} & 68.38 & \textbf{70.15}\\
\midrule
\multirow[c]{8}{*}{4-8-16} & RTN & 76.09 & 47.49 & 81.94 & 46.60 & \underline{79.00} & 81.13 & 81.44 & 58.45 & 71.31 & 69.27\\
 & SmoothQuant & 78.45 & 49.08 & 82.10 & 46.80 & \textbf{79.25} & 82.64 & 83.16 & 60.67 & 71.46 & 70.40\\
 & GPTQ & 78.69 & 49.18 & 82.92 & 46.80 & 78.83 & 82.36 & 82.91 & 61.52 & 71.31 & 70.50\\
 & QuaRot & 79.32 & 48.52 & 83.62 & 47.60 & 78.46 & 84.11 & 83.16 & 60.07 & 72.82 & 70.85\\
 & SpinQuant & \underline{80.27} & 49.90 & 84.22 & \textbf{49.20} & 78.58 & 84.42 & 83.54 & 61.77 & \underline{73.97} & 71.76\\
 & OSTQuant & 79.51 & 50.16 & 84.31 & \underline{48.76} & 78.63 & \underline{84.48} & 83.97 & 62.20 & \textbf{74.04} & 71.78\\
 & DartQuant & 79.64 & \underline{50.41} & \textbf{84.39} & \textbf{49.20} & 78.69 & \textbf{84.55} & \underline{84.43} & \underline{62.63} & 73.96 & \underline{71.99}\\
\rowcolor{softviolet}
\cellcolor{white} & \textbf{\method{}} & \textbf{80.51} & \textbf{50.77} & \underline{84.33} & 48.40 & 78.91 & 84.38 & \textbf{85.23} & \textbf{63.74} & 73.66 & \textbf{72.21}\\
\bottomrule
\end{tabular}%
}

\end{table*}

\paragraph{Task-level evaluation.}
Table~\ref{tab:l3_70b_task_main} expands the largest-scale evaluation to all nine zero-shot tasks on Llama-3-70B under the three low-bit settings. Conditional on the fixed DartQuant-derived $R_1$ base, \method{} achieves the highest average accuracy in every setting, outperforming DartQuant by $0.86$, $1.23$, and $0.22$ points under W4A4KV4, W4A4KV16, and W4A8KV16, respectively. It also ranks first on five, six, and four individual tasks. These results show that, conditional on the fixed base, the aggregate improvements persist across quantization settings and are supported by gains on multiple downstream benchmarks rather than a single task.

\paragraph{Model-family evaluation.}
Table~\ref{tab:qwen25} evaluates four Qwen2.5 models ranging from 1.5B to 14B parameters under W4A4KV16 and W4A8KV16. \method{} outperforms DartQuant in all eight matched settings, with a maximum 0-shot$_9$ accuracy gain of $1.81\%$ on Qwen2.5-3B under W4A4KV16. The improvements remain consistent across every evaluated Qwen2.5 size and both quantization settings. Together with the preceding Llama results, this confirms that the gains extend across model families, parameter scales, and low-bit configurations.

\subsection{Training and Online Efficiency}
\label{sec:efficiencyexp}

Tables~\ref{tab:training_efficiency} and~\ref{tab:measured_efficiency} evaluate rotation-learning and online efficiency, respectively. Table~\ref{tab:training_efficiency} reports optimization throughput and peak GPU memory on Llama-2-13B and Llama-3-8B. Using the shared calibration set, we report completed epochs per GPU-hour to characterize per-epoch optimization efficiency under each method's prescribed schedule. Table~\ref{tab:measured_efficiency} reports quantization quality and inference cost at different Householder depths, alongside fixed-FHT and dense online references. \mbox{The checkpoint,} quantized operators, inputs, backend, and other rotations are fixed within Table~\ref{tab:measured_efficiency}. Prefill and decode latency are reported in milliseconds and milliseconds per token, respectively, and memory in GiB. Complete results and benchmark protocols are provided in \appref{app:training_efficiency} and \appref{app:measured_efficiency}. \appref{app:supp_calibration} reports matched-schedule calibration costs.

Compared with SpinQuant and OSTQuant, \method{} achieves more than $3.2\times$ the per-epoch training throughput and reduces peak GPU memory by at least $78.9\%$, while learning $R_1$, $R_2$, and the online $R_4$. For online deployment, $K_4=4$ provides the best overall quantization quality and is used by default. It adds only $4.3\%$ prefill and $1.0\%$ decode latency over the fixed FHT, while reducing them by $29.6\%$ and $5.9\%$, respectively, relative to the dense online reference. Its peak memory remains within $0.005$~GiB of the fixed FHT and is $0.378$~GiB below the dense reference. 

In the fused W4A4KV4 benchmark, \method{} achieves $6.3$--$12.3\times$ operator-level prefill speedups and $14.9$--$26.5\%$ lower end-to-end prefill latency than learned dense $R_4$ across three models (\appref{app:supp_online}).

\subsection{Ablation Study}
\label{sec:componentanalysis}

\providecommand{\basevalue}[1]{%
\makebox[1.2em][r]{}%
\makebox[2.3em][c]{$#1$}%
\makebox[2.0em][l]{}%
}

\providecommand{\alignedresult}[2]{%
\makebox[1.2em][r]{}%
\makebox[2.3em][c]{$#1$}%
\makebox[2.0em][l]{%
\hspace{0.08em}%
\raisebox{-0.45ex}{%
\textcolor{green!50!black}{$\scriptscriptstyle #2$}%
}%
}%
}

\begin{table}[!ht]
\caption{
\textbf{Component ablation on Llama-3-8B under W4A4KV4.} PPL is averaged over
WikiText-2, PTB, and C4. Checkmarks denote proposed rotations introduced
cumulatively; unmarked sites retain the corresponding DartQuant configuration.
Green subscripts report improvements over DartQuant: $\downarrow$ for PPL and
$\uparrow$ for 0-shot$_9$.
}
\label{tab:componentmain}
\centering
\small
\setlength{\tabcolsep}{4.0pt}
\renewcommand{\arraystretch}{1.18}
\resizebox{0.85\linewidth}{!}{%
\begin{tabular}{@{}cccccc@{}}
\toprule
\multirow[c]{2}{*}{Configuration}
& \multicolumn{3}{c}{\method{} component}
& \multirow[c]{2}{*}{PPL $\downarrow$}
& \multirow[c]{2}{*}{0-shot$_9$ $\uparrow$}
\\
\cmidrule(lr){2-4}
& Residual $R_1$
& Attention $R_2$
& Online MLP $R_4$
& &
\\
\midrule
DartQuant
& --
& --
& --
& \basevalue{10.88}
& \basevalue{61.60}
\\
\method{}-$R_1$
& \cmark
& --
& --
& \alignedresult{10.87}{\downarrow 0.01}
& \alignedresult{61.92}{\uparrow 0.32}
\\
\method{}-$R_{1,2}$
& \cmark
& \cmark
& --
& \alignedresult{\underline{10.83}}{\downarrow 0.05}
& \alignedresult{\underline{62.34}}{\uparrow 0.74}
\\
\rowcolor{softviolet}
\textbf{\method{}}
& \cmark
& \cmark
& \cmark
& \alignedresult{\mathbf{10.79}}{\downarrow 0.09}
& \alignedresult{\mathbf{62.60}}{\uparrow 1.00}
\\[1.5pt]
\bottomrule
\end{tabular}%
}
\end{table}

Table~\ref{tab:componentmain} evaluates the cumulative contributions of $R_1$, $R_2$, and $R_4$ on Llama-3-8B under W4A4KV4, with all other settings fixed. Relative to DartQuant, learning the foldable $R_1$ improves 0-shot$_9$ accuracy by $0.32$ points, and adding the attention-side $R_2$ raises the gain to $0.74$ points while further reducing PPL. The complete \method{} with learned online $R_4$ reaches a $1.00$-point accuracy gain and reduces PPL from $10.88$ to $10.79$. Table~\ref{tab:r4_objective_cache_ablation} further examines how $R_4$ is learned: projection guidance improves accuracy over reconstruction alone, cache regeneration improves both metrics over a stale cache, and the truncated metric obtains similar results to the full projection. Together, these results demonstrate the complementary effects of the proposed rotations and support the evaluated learning choices for $R_4$. Task-level results and sensitivity analyses are provided in \appref{app:focusedexp}. 
Appendices~\ref{app:supp_seeds} and~\ref{app:supp_online} extend the fixed-FHT comparison across seeds, models, and bit settings.

\section{Conclusion}

In this paper, we presented \method{}, an efficient framework for learning foldable and online rotations in low-bit LLM quantization. By composing fixed orthogonal bases with short Householder chains, \method{} reduces the learnable state of dense rotations from quadratic to linear for fixed depth while preserving exact orthogonality. Projection-guided objectives penalize distortion after immediate linear projections, while progressive calibration learns the online rotation from representations consistent with the fixed upstream configuration. Foldable rotations are absorbed into weights, and the online rotation combines an FHT with learned reflections for log-linear complexity at fixed depth. Across all 23 matched settings under the stated base choices, \method{} outperforms DartQuant in 0-shot$_9$ accuracy by up to $1.81\%$. On Llama-3-8B, the online rotation improves quantization quality over the fixed FHT with only $4.3\%$ prefill and $1.0\%$ decode latency overhead in the depth benchmark. 
Fusing the non-foldable rotation with activation quantization yields up to a $12.3\times$ operator-level prefill speedup over learned dense rotation (\appref{app:supp_online}).

\clearpage
\endgroup
\subsection*{Reproducibility Statement}

Section~\ref{sec:method} provides the complete formulation of \method{}, and Section~\ref{sec:experiments} describes the evaluated models, datasets, baselines, quantization settings, and metrics. Appendix~\ref{app:implementation} documents reference-cache construction, optimization and initialization settings, evaluation procedures, and hardware measurement protocols. Theoretical analyses are provided in Appendix~\ref{app:compacttheory}, with additional ablations and detailed results reported in Appendices~\ref{app:focusedexp} and~\ref{app:complete_results}.

\subsection*{Ethics Statement}

This work studies efficient post-training quantization of publicly available pretrained language models and does not involve human-subject studies, collection of personal data, or deployment in sensitive application domains. Our experiments use publicly available models, datasets, and evaluation benchmarks under standard research protocols. We do not identify additional ethical concerns specific to the proposed methodology.

\subsection*{AI Use Statement}

Generative AI tools were used to assist with language editing and manuscript consistency checks, including improvements to grammar, clarity, and presentation. The authors reviewed and revised all AI-assisted text and take full responsibility for the methods, experiments, results, and conclusions presented in this work.

\begingroup
\bibliography{references}
\bibliographystyle{iclr2027_conference}
\endgroup

\appendix
\clearpage
\setlength{\belowcaptionskip}{11pt}
\section*{Appendix Contents}
\phantomsection \addcontentsline{toc}{section}{Appendix Contents} \begingroup \small \setlength{\parskip}{2pt}
\appcontentsentry{app:related}{Related Work}
\appcontentsentry{app:implementation}{Implementation and Measurement Details}
\appcontentssubentry{app:cacheconstruction}{Calibration-Cache Construction}
\appcontentssubentry{app:impldetails}{Optimization and Initialization}
\appcontentssubentry{app:evaluationprotocol}{Evaluation Protocol}
\appcontentssubentry{app:measured_efficiency}{Online $R_4$ Benchmark Protocol}
\appcontentssubentry{app:training_efficiency}{Complete Rotation-Learning Efficiency Results}
\appcontentsentry{app:compacttheory}{Proofs and Computational Complexity}
\appcontentssubentry{app:reflectiongeometry}{Paired-Reflection Initialization and Geometry}
\appcontentssubentry{app:outputmetric}{Projection-Metric Analysis}
\appcontentssubentry{app:costproof}{Parameter and Arithmetic Costs}
\appcontentsentry{app:focusedexp}{Additional Experimental Analyses}
\appcontentssubentry{app:componentdetail}{Component Ablation and Task-Level Results}
\appcontentssubentry{app:r2depth}{$R_2$ Reflection-Depth Ablation}
\appcontentssubentry{app:basesensitivity}{$R_1$ Base Sensitivity and Progressive Construction}
\appcontentsentry{app:complete_results}{Detailed Llama Task- and Corpus-Level Results}
\appcontentsentry{app:supp_experiments}{Supplementary Experiments}
\appcontentssubentry{app:supp_seeds}{Calibration-Seed Variability}
\appcontentssubentry{app:supp_objectives}{Online Rotation Objectives and Error Propagation}
\appcontentssubentry{app:supp_calibration}{End-to-End Calibration Cost}
\appcontentssubentry{app:supp_online}{Online $R_4$ Deployment Comparisons}
\appcontentssubentry{app:supp_structured}{Structured Quantization Baselines}
\appcontentssubentry{app:supp_reasoning}{Reasoning-Model Evaluation}
\endgroup

\raggedbottom

\appsection{Related Work}{app:related}

\paragraph{Post-training quantization and representation transformation.}
Both pruning~\citep{hao2026tompruning} and post-training quantization (PTQ) can compress pretrained LLMs without full-model retraining. For weight-only quantization, GPTQ \citep{frantar2022gptq} uses approximate second-order reconstruction to compensate for rounding error, AWQ \citep{lin2023awq} rescales activation-salient channels to protect important weights, and SpQR \citep{dettmers2023spqr} retains a sparse set of sensitive weights in higher precision. Joint weight--activation quantization is further complicated by activation outliers that dominate the low-bit dynamic range. LLM.int8() \citep{dettmers2022llmint8} isolates such dimensions through mixed precision; SmoothQuant \citep{xiao2023smoothquant} applies an equivalent scaling transformation; Outlier Suppression+ \citep{wei2023osplus} combines equivalent shifting and scaling; and RPTQ \citep{yuan2023rptq} reduces inter-channel range variation through reordering and grouping. OmniQuant \citep{shao2024omniquant} jointly learns equivalent transformations and weight-clipping parameters, while AffineQuant \citep{ma2024affinequant} optimizes equivalent affine transformations.

\paragraph{Orthogonal rotations and structured parameterizations.}
Orthogonal rotations preserve vector geometry, and function-preserving rotations can often be fused into adjacent linear weights. QuIP \citep{chee2023quip} and QuIP\# \citep{tseng2024quipsharp} use randomized incoherence processing for weight quantization, while QuaRot \citep{ashkboos2024quarot} applies randomized Hadamard rotations across residual, attention, MLP, and KV-cache paths. SpinQuant \citep{liu2024spinquant} learns dense orthogonal rotations, OSTQuant \citep{hu2025ostquant} jointly optimizes orthogonal and scaling transformations, and DartQuant \citep{shao2025dartquant} improves rotation-learning efficiency through distribution-aware local calibration. Other structured transformations include the blockwise rotations and permutations of DuQuant \citep{lin2024duquant}, the Kronecker-structured affine maps of FlatQuant \citep{sun2024flatquant}, and the Givens rotations with channelwise scaling of ParoQuant \citep{liang2025paroquant}. DFRot \citep{xiang2025dfrot} refines rotations with a weighted objective for massive activations, RUQuant \citep{liu2026ruquant} combines Householder reflections and Givens rotations to refine uniform activation quantization, and HARP \citep{zagitov2026harp} uses Hadamard-preconditioned block-orthogonal stages. 
ButterflyQuant~\citep{xu2025butterflyquant} learns orthogonal butterfly transforms parameterized by Givens angles. We compare ButterflyQuant and RUQuant under a common evaluation setting in \appref{app:supp_structured}. 
In contrast, \method{} applies short Householder chains to $R_1$, $R_2$, and $R_4$, combines representation reconstruction with interface-specific projection guidance, and executes the learned online $R_4$ in $\mathcal{O}(d_f\log d_f)$ time for fixed $K_4$.

\textbf{Efficient inference.} The computational and memory demands of long-sequence generation motivate efficient attention and low-bit quantization. In vision Transformers, linear attention methods address the low-rank bottleneck~\citep{flatten,rala}, capture both same- and opposite-polarity query--key interactions~\citep{polaformer,polaformer++}, or restore the influence of query norms~\citep{nalaformer}. For LLMs, LoLCATs~\citep{lolcats} linearizes pretrained models through attention transfer followed by low-rank adaptation, while STILL~\citep{meng2026still} applies sparse softmax attention to salient tokens and linear attention to the remaining context. Beyond efficient attention, low-bit quantization reduces memory traffic, but preserving reasoning accuracy remains challenging. \citet{Hurt_Reasoning} find that the effect of low-bit quantization on reasoning depends on model and task. \citet{Reasoning_NPU} document failures of aggressive weight--activation quantization during long generation on Ascend. In \appref{app:supp_reasoning}, we therefore complement perplexity and short-form zero-shot accuracy with generation-based evaluation to assess how well a model calibrated on short sequences retains its reasoning ability during long-form generation.

\appsection{Implementation and Measurement Details}{app:implementation}
\vspace{1ex}
\appsubsection{Calibration-Cache Construction}{app:cacheconstruction}

The reference caches for $R_1$ and $R_2$ are collected once from the original full-precision model. The $R_1$ cache contains residual-stream states entering the self-attention and gated-MLP sublayers. All entries contribute to representation reconstruction, while self-attention entries additionally measure the error propagated through the corresponding value projection $W_{v,\ell}$.

For each layer $\ell$, the $R_2$ cache contains full-precision attention contexts immediately before the output projection $W_{o,\ell}$. These references measure both representation reconstruction and the resulting error after $W_{o,\ell}$. Let $h_q$ be the number of query heads, $d_h$ the dimension of each head, and $g(j)$ the KV group associated with query head $j$. For a fixed layer, the full rotation is assembled from headwise blocks as
\begin{equation}
R_{2,\ell}=\operatorname{blkdiag}_{j=1}^{h_q}R_{2,g(j)},
\qquad
R_{2,g}=B_{2,g}\prod_{i=1}^{K_2}P(v_{2,g,i})\in\mathbb R^{d_h\times d_h}.
\label{eq:r2_group_blocks}
\end{equation}
Here $B_{2,g}$ is the fixed orthogonal base for group $g$. All query heads in the same KV group share the learned block $R_{2,g}$. Thus $K_2=4$ denotes four reflections per KV group; the layerwise $R_{2,\ell}$ repeats these blocks across the concatenated attention width $h_qd_h$. Equation~(\ref{eq:stage1_objective}) gives the single-rotation template: for $R_{2,\ell}$, its constraint $R\in\mathcal H_K(B)$ applies separately to each learned block $R_{2,g}\in\mathcal H_{K_2}(B_{2,g})$, not to the assembled $R_{2,\ell}$. The reconstruction and $W_{o,\ell}$ projection losses are evaluated on the assembled block-diagonal rotation and the concatenated attention context.

Let $\mathcal G_g$ be the set of query heads sharing KV group $g$, with $r=|\mathcal G_g|$, and let $X_{n,j}\in\mathbb R^{1\times d_h}$ be the attention context of token $n$ at query head $j$. With $\mathcal Q_A$ denoting the activation quantizer, define
\begin{equation}
e_{n,j}
=\frac{\|\mathcal Q_A(X_{n,j}R_{2,g(j)})-X_{n,j}R_{2,g(j)}\|_2^2}
{\|X_{n,j}\|_2^2+\epsilon},
\quad
\bar e_{n,g}=\frac{1}{r}\sum_{j\in\mathcal G_g}e_{n,j}.
\end{equation}
Because $R_{2,g(j)}$ is orthogonal, $e_{n,j}$ equals the normalized quantization error after mapping the activation back with $R_{2,g(j)}^{\top}$. For $N$ cached tokens and $G$ KV groups, the head-balancing regularizer is
\begin{equation}
\mathcal L_{\mathrm{bal}}
=\frac{1}{NG}\sum_{n=1}^{N}\sum_{g=1}^{G}
\frac{\frac{1}{r}\sum_{j\in\mathcal G_g}
(e_{n,j}-\bar e_{n,g})^2}
{\bar e_{n,g}^{\,2}+\epsilon}.
\end{equation}
This term penalizes relative variation in quantization error among query heads sharing a KV group, so a large error in one head cannot be hidden by the group average. Writing $X_n=[X_{n,1},\ldots,X_{n,h_q}]\in\mathbb R^{1\times h_qd_h}$ for the concatenated attention context, the complete $R_2$ learning objective is
\begin{equation}
\mathcal L_{2,\ell}(R_{2,\ell})
=\mathbb E_{X\sim\mathcal D_{2,\ell}}
\left[\mathcal L_{\mathrm{ref}}(X;R_{2,\ell})
+\lambda_2\mathcal L_{\mathrm{proj}}(X;R_{2,\ell},W_{o,\ell})\right]
+\lambda_{\mathrm{bal}}\mathcal L_{\mathrm{bal}}.
\label{eq:r2_complete_objective}
\end{equation}
We set $\lambda_2=0.01$ for every evaluated model. For multi-head attention, $\lambda_{\mathrm{bal}}=0$; for grouped-query attention, $\lambda_{\mathrm{bal}}=0.03$. Both objectives include the full $W_{o,\ell}$ projection term, which is evaluated after concatenating the quantization errors of all query heads. The head-balancing regularizer is an additional GQA term, not a replacement for projection guidance.

After Stage I, $R_1$ and $R_2$ are inserted and frozen, and activation quantization is enabled at the corresponding upstream interfaces. We rerun the calibration data and collect the pre-down-projection gated-MLP states $X_{\mathrm{ff},\ell}$ used to learn $R_4$. In the default cache-construction pass, upstream weights remain at 16 bits and the enabled activation quantizers use A4. Consequently, the $R_4$ cache reflects the fixed upstream rotations and activation-quantization configuration, while excluding effects of upstream weight quantization at deployment.

\appsubsection{Optimization and Initialization}{app:impldetails}

\paragraph{Comparison protocol.}
We compare \method{} with round-to-nearest (RTN), Smooth\-Quant~\citep{xiao2023smoothquant}, GPTQ~\citep{frantar2022gptq}, QuaRot~\citep{ashkboos2024quarot}, SpinQuant~\citep{liu2024spinquant}, OSTQuant~\citep{hu2025ostquant}, and DartQuant~\citep{shao2025dartquant}. DartQuant serves as the primary matched baseline because \method{} retains its rotation placement and quantization protocol while replacing dense rotation adaptation with the proposed Householder parameterization and projection-guided learning. Quantizers, clipping rules, group sizes, tokenizers, and evaluation code are matched wherever applicable. FlatQuant~\citep{sun2024flatquant} is discussed separately because it jointly changes the affine transformation and fused-kernel stack, while the main rotation-learning tables use a shared quantization pipeline. We additionally isolate its Kronecker structure at the online $R_4$ site in \appref{app:supp_online}.

\paragraph{Optimization setup.}
Unless otherwise specified, rotation learning uses 128 WikiText-2 samples with seed 0. Learning $R_1$ and $R_2$ uses sequences of length 2048, while the $R_4$ calibration cache retains 128 tokens per sample following the same token-selection rule as DartQuant. We optimize only the Householder parameters for 20 epochs using Adam with $(\beta_1,\beta_2)=(0.9,0.999)$ and learning rates of $0.01$ for $R_1$ and $R_2$ and $0.003$ for $R_4$. Pretrained weights, selected orthogonal bases, and quantizer settings remain fixed, and rounding follows the straight-through estimator used by the matched DartQuant implementation. For $R_1$, \texttt{global\_loss\_weight} and \texttt{pref\_aq\_lambda} are set to $1$, while the scale, zero-point, range, and rounding regularization weights are zero. The projection weight \texttt{v\_lambda} is $0.001$ for Llama-2-7B, $0.01$ for Llama-2-13B/70B, $0.10$ for Llama-3-8B/70B and Qwen2.5-7B, and $0.05$ for Qwen2.5-1.5B/3B/14B. For $R_2$, Llama-2 models use \texttt{aq}, whereas Llama-3 and Qwen2.5 use \texttt{gqa\_aq}; both include the $W_o$ projection term in Eq.~(\ref{eq:r2_complete_objective}) with $\lambda_2=0.01$. The \texttt{gqa\_aq} objective additionally uses \texttt{gqa\_balance\_lambda}$=0.03$ and \texttt{tail\_lambda}$=0$. We set \texttt{tail\_tau} to $0.95$ for Llama-3-8B/70B and Qwen2.5-7B and to $0.90$ for Qwen2.5-1.5B/3B/14B; these values have no effect when \texttt{tail\_lambda}$=0$. For $R_4$, $\lambda_{\mathrm{act}}$ in Eq.~(\ref{eq:r4objectivemain}) is set to $0.05$ for Llama-2 and $0.10$ for Llama-3 and Qwen2.5.

During rotation learning, activations use asymmetric 4-bit quantization with a 0.9 clipping ratio. The $R_1$ and $R_4$ activation groups span the full feature dimension, whereas $R_2$ uses groups of 128. At evaluation, weights use symmetric 4-bit quantization with group size 128 and activations use the same asymmetric setting at their evaluated bit width. The 4-bit key/value cache uses asymmetric quantization with group size 128, while the KV16 settings retain the cache at 16-bit precision. The truncated $R_4$ metric uses the leading $r=256$ singular components of the full-precision effective weight $\widetilde{W}_{\mathrm{down},\ell}=W_{\mathrm{down},\ell}R_1$. This rank is fixed across layers and throughout $R_4$ learning.

We use an even Householder depth and initialize each consecutive pair with normals $\mathbf u$ and $(\mathbf u+\delta\mathbf z)/\lVert\mathbf u+\delta\mathbf z\rVert_2$, where $\mathbf z\perp\mathbf u$ and $\delta=10^{-3}$. The resulting transform is exactly orthogonal and begins near, rather than exactly at, its selected base. Unless varied in an ablation, every evaluated model uses $K_1=K_2=K_4=4$ and deploys $(R_1,R_2,R_4)$. Qwen2.5-14B uses the same rotation depth, initialization, and learning-rate schedule as Qwen2.5-7B. The default base is Hadamard. For Llama-3-70B, $R_1$ uses the orthogonal $R_1$ from the matched DartQuant configuration as a fixed base; the Householder parameter and optimization costs for the shared-base run are conditional on this fixed base. The first-run cost including its construction is discussed in Appendix~\ref{app:basesensitivity}. This model-specific exception is analyzed in Appendix~\ref{app:basesensitivity}. $R_4$ uses the fixed normalized Hadamard/FHT base in the default \method{} configurations.

The model-specific weights $\lambda_v$ (the value-projection coefficient \texttt{v\_lambda}) and $\lambda_{\mathrm{act}}$ control the strength of $R_1$ value-projection guidance and $R_4$ activation reconstruction, respectively. We compare a small set of candidate weights and select them based on reconstruction error on held-out samples. The default depth of four reflections is supported by the $R_2$ accuracy ablation in Table~\ref{tab:r2depth} and the $R_4$ accuracy--latency benchmark in Table~\ref{tab:measured_efficiency}.

\appsubsection{Evaluation Protocol}{app:evaluationprotocol}

We evaluate the publicly released Llama-2 \citep{touvron2023llama2}, Llama-3 \citep{dubey2024llama3}, and Qwen2.5 \citep{qwen2024qwen25} checkpoints. Each full-precision model and all of its quantized variants use the same tokenizer, preprocessing, sample order, context handling, and evaluation code.

\paragraph{Perplexity.}
\vspace{-1ex}
We report perplexity on WikiText-2 \citep{merity2017pointer}, Penn Treebank (PTB) \citep{marcus1994ptb}, and C4 \citep{raffel2020t5}. The main tables report the arithmetic mean across the three corpora. For the evaluated Llama models, Appendix~\ref{app:complete_results} provides the individual corpus values.

\paragraph{Zero-shot accuracy.}
\vspace{-1ex}
We evaluate WinoGrande \citep{sakaguchi2020winogrande}, SocialIQA \citep{sap2019socialiqa}, PIQA \citep{bisk2020piqa}, OpenBookQA \citep{mihaylov2018openbookqa}, LAMBADA \citep{paperno2016lambada}, HellaSwag \citep{zellers2019hellaswag}, ARC-Easy and ARC-Challenge \citep{clark2018arc}, and MMLU \citep{hendrycks2020mmlu} without demonstrations. The arithmetic mean across these nine tasks is denoted 0-shot$_9$. All methods use identical task configurations and scoring procedures. Task-level results appear in Table~\ref{tab:l3_70b_task_main} for Llama-3-70B and in Appendix~\ref{app:complete_results} for the other Llama models.

\appsubsection{Online $R_4$ Benchmark Protocol}{app:measured_efficiency}

Table~\ref{tab:measured_efficiency} measures Llama-3-8B under W4A4KV4 on one NVIDIA RTX A6000 using CUDA 11.8, PyTorch 2.6.0+cu118, Transformers 4.44.2, and eager Hugging Face execution. The checkpoint, quantized linear kernels, input, and decoding backend are fixed across all measurements. The fixed FHT is the primary runtime baseline for measuring the overhead of the learned reflections. The dense row is a structural cost reference that applies a dense $d_f\times d_f$ online transform with the same activation shape and numerical precision; it is not a separately optimized quantization configuration, so no quantization-quality result is assigned to it. Prefill uses batch size 1 and 2048 input tokens with KV-cache construction enabled. Decoding performs 128 cached one-token forward passes with greedy token selection and reports their mean latency per token. Timings use synchronized CUDA events. We discard three warm-up runs and report the median of ten measured runs. 
\appref{app:supp_online} gives the separate protocol for the fused implementations and the independently trained dense and Kronecker alternatives.

Measurements begin after model construction and deployment preparation, and exclude model loading, rotation construction, quantizer fitting, weight packing, and graph compilation. CUDA peak-memory statistics are reset before each run. Peak memory is the maximum allocated device memory observed during prefill or decoding, followed by the median across measured runs; it excludes host memory, reserved CUDA memory, and allocations made before the timed benchmark.

\appsubsection{Complete Rotation-Learning Efficiency Results}{app:training_efficiency}

Table~\ref{tab:training_efficiency_full} extends the rotation-learning comparison in Table~\ref{tab:training_efficiency} to all three models and reports normalized output error. Throughput denotes completed optimization epochs per GPU-hour under each method's prescribed schedule. Because the methods optimize different rotation sets, this metric characterizes per-epoch optimization efficiency rather than identical end-to-end workloads. Memory denotes peak GPU allocation during rotation learning. Output error averages the normalized value-projection error $\mathcal{L}_{\mathrm{proj}}(X;R,W_v)$ over the shared residual-stream calibration references and associated value projections. Detailed optimization schedules are provided in \appref{app:impldetails}.

\begin{table*}[t]
\centering
\caption{\textbf{Complete comparison of rotation-learning throughput, peak GPU memory, and normalized value-projection output error.} Best and second-best results for each model and metric are shown in bold and underlined, respectively.}
\label{tab:training_efficiency_full}
\small
\setlength{\tabcolsep}{6.0pt}
\renewcommand{\arraystretch}{1.08}
\begin{tabular}{@{}ccccc@{}}
\toprule
Cost & Method & Llama-2-7B & Llama-2-13B & Llama-3-8B \\
\midrule
\multirow[c]{4}{*}{\shortstack{Throughput $\uparrow$\\(epochs/GPU-hour)}}
& SpinQuant & 8.90 & 3.88 & 8.33 \\
& OSTQuant & 40.24 & 3.43 & 38.62 \\
& DartQuant & \textbf{137.14} & \textbf{85.31} & \textbf{128.57} \\
& \method{} & \underline{107.25} & \underline{60.23} & \underline{126.91} \\
\midrule
\multirow[c]{4}{*}{\shortstack{Peak memory $\downarrow$\\(GiB)}}
& SpinQuant & 106.08 & 256.56 & 126.68 \\
& OSTQuant & 157.12 & 374.32 & 153.97 \\
& DartQuant & \textbf{16.37} & \textbf{20.37} & \textbf{16.39} \\
& \method{} & \underline{24.58} & \underline{30.64} & \underline{26.68} \\
\midrule
\multirow[c]{4}{*}{\shortstack{Output error $\downarrow$}}
& SpinQuant & 0.01560 & 0.01348 & 0.01664 \\
& OSTQuant & 0.01529 & 0.01321 & 0.01645 \\
& DartQuant & \underline{0.01482} & \underline{0.01259} & \underline{0.01577} \\
& \method{} & \textbf{0.01452} & \textbf{0.01162} & \textbf{0.01534} \\
\bottomrule
\end{tabular}
\end{table*}

Although DartQuant attains higher throughput and lower peak memory under its shorter two-rotation schedule, \method{} additionally learns the online $R_4$ and achieves 60.23--126.91 epochs per GPU-hour while keeping peak memory below 31~GiB. Compared with SpinQuant and OSTQuant, it achieves at least $2.66\times$ the per-epoch throughput and reduces peak GPU memory by at least $76.8\%$ across the three models. It also achieves the lowest normalized output error on all three models.

\vspace{-2ex}
\appsection{Proofs and Computational Complexity}{app:compacttheory}
\appsubsection{Paired-Reflection Initialization and Geometry}{app:reflectiongeometry}

This section characterizes the paired-reflection initialization used in Section~\ref{sec:method}. It explains why consecutive nearly identical Householder reflections initialize the learned correction close to the identity while preserving exact orthogonality.

\paragraph{Paired near-base initialization.}
For unit $\mathbf u_j$, choose $\mathbf z_j\perp\mathbf u_j$ and define $\mathbf v_j(\epsilon)=(\mathbf u_j+\epsilon\mathbf z_j)/ \lVert\mathbf u_j+\epsilon\mathbf z_j\rVert_2$ and $R(\epsilon)=B\prod_{j=1}^{M}P(\mathbf u_j)P(\mathbf v_j(\epsilon))$. Let $Q_j(\epsilon)=P(\mathbf u_j)P(\mathbf v_j(\epsilon))$. Every $Q_j(\epsilon)$ and $B$ are orthogonal, which immediately gives $R(\epsilon)^\top R(\epsilon)=I$.

Let $\theta_j$ be the angle between $\mathbf u_j$ and $\mathbf v_j(\epsilon)$. Orthogonality of $\mathbf u_j$ and $\mathbf z_j$ gives
\begin{equation}
\sin\theta_j
=\frac{|\epsilon|\lVert\mathbf z_j\rVert_2}
{\sqrt{1+\epsilon^2\lVert\mathbf z_j\rVert_2^2}}.
\end{equation}
The product of two reflections is a rotation by $2\theta_j$ on $\operatorname{span}\{\mathbf u_j,\mathbf z_j\}$ and the identity on its orthogonal complement. Therefore,
\begin{equation}
\lVert Q_j(\epsilon)-I\rVert_2
=2\sin\theta_j
=2\frac{|\epsilon|\lVert\mathbf z_j\rVert_2}
{\sqrt{1+\epsilon^2\lVert\mathbf z_j\rVert_2^2}}.
\end{equation}
Telescoping the product $\prod_jQ_j(\epsilon)$ and using the unit spectral norm of every orthogonal prefix yields
\begin{equation}
\lVert R(\epsilon)-B\rVert_2
\leq\sum_{j=1}^{M}\lVert Q_j(\epsilon)-I\rVert_2.
\end{equation}
Substituting the single-pair expression above and using $\sqrt{1+a^2}\geq1$ gives
\begin{equation}
\lVert R(\epsilon)-B\rVert_2
\leq2|\epsilon|\sum_{j=1}^{M}\lVert\mathbf z_j\rVert_2.
\end{equation}

It remains to compute the first-order direction. Differentiating the normalized perturbation at zero gives $\mathbf v_j'(0)=\mathbf z_j$ and hence
\begin{equation}
\left.\frac{\mathrm d}{\mathrm d\epsilon}P(\mathbf v_j(\epsilon))
\right|_{\epsilon=0}
=-2(\mathbf z_j\mathbf u_j^\top+\mathbf u_j\mathbf z_j^\top).
\end{equation}
Using $P(\mathbf u_j)\mathbf u_j=-\mathbf u_j$ and $P(\mathbf u_j)\mathbf z_j=\mathbf z_j$, we obtain $Q_j'(0)=2(\mathbf u_j\mathbf z_j^\top- \mathbf z_j\mathbf u_j^\top)$. Since $Q_j(0)=I$ for every $j$, the product rule gives
\begin{equation}
R'(0)=2B\sum_{j=1}^{M}
(\mathbf u_j\mathbf z_j^\top-\mathbf z_j\mathbf u_j^\top).
\end{equation}

\paragraph{Finite-angle interpretation.}
For unit normals $\mathbf u$ and $\mathbf v$, the product $P(\mathbf u)P(\mathbf v)$ fixes their common orthogonal complement and acts on their span as a rotation through twice the angle between the normal lines (up to orientation). Consequently, every planar rotation can be represented by a reflection pair, while identical normals yield the identity. This is the finite-angle counterpart of the local statement above.

\appsubsection{Projection-Metric Analysis}{app:outputmetric}

\paragraph{Proof of Proposition~\ref{prop:metric_equivalence}.}
Let $A=WW^\top$. If $A=cI_d$, then for every $E$,
\begin{equation}
\lVert EW\rVert_F^2
=
\operatorname{tr}(E^\top EA)
=
c\operatorname{tr}(E^\top E)
=
c\lVert E\rVert_F^2.
\end{equation}
Conversely, suppose Eq.~(\ref{eq:metric_equivalence}) holds for every $E$. For any $\mathbf z\in\mathbb{R}^d$, choose an $E$ whose first row is $\mathbf z^\top$ and whose remaining rows are zero. Then $\mathbf z^\top A\mathbf z=c\mathbf z^\top\mathbf z$ for every $\mathbf z$, which implies $A=cI_d$. If $A$ is not a scaled identity, it has two unit eigenvectors $\mathbf u_i$ and $\mathbf u_j$ with distinct eigenvalues $\lambda_i$ and $\lambda_j$. Constructing $E_a$ and $E_b$ from these vectors gives $\lVert E_a\rVert_F=\lVert E_b\rVert_F=1$ but $\lVert E_aW\rVert_F^2=\lambda_i\neq\lambda_j=\lVert E_bW\rVert_F^2$, proving the claim.

\paragraph{Truncated down-projection metric.}
Let $X_{\mathrm{ff},\ell}$ denote a cached gated-MLP activation generated under the fixed Stage-I rotation-and-activation-quantization configuration. After applying $R_{4,\ell}$, quantizing the rotated activation, and mapping it back to the original basis, its reconstruction is
\begin{equation}
\widehat X_{\mathrm{ff},\ell}
=
\mathcal{Q}
\left(
X_{\mathrm{ff},\ell}R_{4,\ell}
\right)
R_{4,\ell}^\top .
\label{eq:r4_reconstruction}
\end{equation}
Define the corresponding activation-space error as
\begin{equation}
E_\ell
=
\widehat X_{\mathrm{ff},\ell}
-
X_{\mathrm{ff},\ell}.
\label{eq:r4_activation_error}
\end{equation}
Following Stage I, let
\begin{equation}
\widetilde{W}_{\mathrm{down},\ell}
=
W_{\mathrm{down},\ell}R_1
\label{eq:effective_down_projection}
\end{equation}
denote the full-precision effective down-projection weight. At deployment, $R_{4,\ell}^{\top}$ is further folded into this weight, giving $\widehat{W}_{\mathrm{down},\ell}=R_{4,\ell}^{\top}\widetilde{W}_{\mathrm{down},\ell}$. The resulting error at the down-projection output is therefore
\begin{equation}
E_\ell\widetilde{W}_{\mathrm{down},\ell},
\end{equation}
with squared magnitude $\lVert E_\ell\widetilde{W}_{\mathrm{down},\ell}\rVert_F^2$.

Let $\widetilde{W}_{\mathrm{down},\ell}\in\mathbb{R}^{d_f\times d}$ and $q=\min(d_f,d)$. Its thin singular value decomposition is
\begin{equation}
\widetilde{W}_{\mathrm{down},\ell}
=
U_\ell\Sigma_\ell V_\ell^\top,
\end{equation}
where the singular values satisfy
$\sigma_{\ell,1}\geq\sigma_{\ell,2}\geq\cdots$.
Since $q>256$ for all evaluated layers, we fix the truncated rank to $r=256$. We retain the corresponding leading singular components and define
\begin{equation}
G_\ell
=
U_{\ell,1:r}\Sigma_{\ell,1:r}.
\label{eq:lowrank_metric}
\end{equation}
By the unitary invariance of the Frobenius norm,
\begin{align}
\left\lVert
E_\ell\widetilde{W}_{\mathrm{down},\ell}
\right\rVert_F^2
&=
\left\lVert
E_\ell U_\ell\Sigma_\ell
\right\rVert_F^2
\nonumber\\
&=
\sum_{i=1}^{q}
\sigma_{\ell,i}^{2}
\left\lVert
E_\ell\mathbf{u}_{\ell,i}
\right\rVert_2^2,
\label{eq:exact_output_expansion}
\end{align}
where $\mathbf{u}_{\ell,i}$ is the $i$-th left singular vector of
$\widetilde{W}_{\mathrm{down},\ell}$. The truncated metric retains the leading terms:
\begin{equation}
\left\lVert
E_\ell G_\ell
\right\rVert_F^2
=
\sum_{i=1}^{r}
\sigma_{\ell,i}^{2}
\left\lVert
E_\ell\mathbf{u}_{\ell,i}
\right\rVert_2^2.
\label{eq:truncated_output_expansion}
\end{equation}
Subtracting Eq.~(\ref{eq:truncated_output_expansion}) from
Eq.~(\ref{eq:exact_output_expansion}) gives
\begin{align}
0
&\leq
\left\lVert
E_\ell\widetilde{W}_{\mathrm{down},\ell}
\right\rVert_F^2
-
\left\lVert
E_\ell G_\ell
\right\rVert_F^2
\nonumber\\
&=
\sum_{i=r+1}^{q}
\sigma_{\ell,i}^{2}
\left\lVert
E_\ell\mathbf{u}_{\ell,i}
\right\rVert_2^2
\nonumber\\
&\leq
\sigma_{\ell,r+1}^{2}
\sum_{i=r+1}^{q}
\left\lVert
E_\ell\mathbf{u}_{\ell,i}
\right\rVert_2^2
\nonumber\\
&\leq
\sigma_{\ell,r+1}^{2}
\left\lVert
E_\ell
\right\rVert_F^2.
\label{eq:lowrank_output_bound}
\end{align}
Thus, $\lVert E_\ell G_\ell\rVert_F^2$ is exactly the contribution of the retained leading singular components to the squared effective down-projection error. Equation~(\ref{eq:lowrank_output_bound}) bounds the omitted contribution using the first discarded singular value and the total activation-space error.

At the fixed rank $r=256$, the retained metric is optimal in the following worst-case spectral-norm sense. Let
\[
A_\ell
=
\widetilde{W}_{\mathrm{down},\ell}
\widetilde{W}_{\mathrm{down},\ell}^{\top},
\qquad
A_{\ell,r}
=
G_\ell G_\ell^\top
=
U_{\ell,1:r}\Sigma_{\ell,1:r}^{2}U_{\ell,1:r}^{\top}.
\]
The eigenvalues of $A_\ell$ are $\sigma_{\ell,i}^{2}$. Therefore, the
Eckart--Young--Mirsky theorem gives
\begin{equation}
A_{\ell,r}
\in
\arg\min_{M:\,\operatorname{rank}(M)\leq r}
\left\lVert A_\ell-M\right\rVert_2,
\qquad
\left\lVert A_\ell-A_{\ell,r}\right\rVert_2
=
\sigma_{\ell,r+1}^{2}.
\label{eq:fixed_rank_metric_optimality}
\end{equation}
Because $A_{\ell,r}$ is positive semidefinite and has rank at most $r$, it is feasible for the factorized class $M=GG^\top$. Moreover, for any symmetric matrix $D$,
\begin{equation}
\sup_{E\neq 0}
\frac{
\left|
\operatorname{tr}(E^\top ED)
\right|
}{
\lVert E\rVert_F^2
}
=
\lVert D\rVert_2,
\end{equation}
where equality is attained by placing an eigenvector corresponding to an eigenvalue of largest magnitude of $D$ in one row of $E$. Consequently, for any factor $G$ of rank at most $r$,
\begin{equation}
\sup_{E\neq 0}
\frac{
\left|
\lVert E\widetilde{W}_{\mathrm{down},\ell}\rVert_F^2
-
\lVert EG\rVert_F^2
\right|
}{
\lVert E\rVert_F^2
}
=
\left\lVert
A_\ell-GG^\top
\right\rVert_2.
\end{equation}
Equation~(\ref{eq:fixed_rank_metric_optimality}) therefore shows that $G_\ell$ is an optimal rank-$r$ factor for minimizing the worst-case discrepancy between the exact and truncated projection metrics.

The $R_4$ objective combines the retained low-rank metric with an activation-space term:
\begin{equation}
\mathcal{L}_{4,\ell}
=
\left\lVert
E_\ell G_\ell
\right\rVert_F^2
+
\lambda_{\mathrm{act}}
\left\lVert
E_\ell
\right\rVert_F^2,
\qquad
\lambda_{\mathrm{act}}>0.
\label{eq:r4_surrogate_appendix}
\end{equation}
The first term weights errors along the leading left-singular directions of $\widetilde{W}_{\mathrm{down},\ell}$ by their singular values, while the second measures activation error in all directions, including those omitted by the truncated metric. This matches the $R_4$ objective in Eq.~(\ref{eq:r4objectivemain}).

\appsubsection{Parameter and Arithmetic Costs}{app:costproof}

For a token matrix $X\in\mathbb{R}^{n\times d}$, one Householder factor is applied as
\begin{equation}
XP(\mathbf v)
=
X-2(X\mathbf u)\mathbf u^\top .
\label{eq:hh_matrix_application}
\end{equation}
Computing $X\mathbf u$ and the subsequent rank-one update requires approximately $2nd$ multiply-adds. A depth-$K$ chain therefore stores $Kd$ scalar entries and requires approximately
\begin{equation}
2nKd
\label{eq:hh_chain_cost}
\end{equation}
multiply-adds, without materializing a dense $d\times d$ matrix. In comparison, applying a dense learned rotation requires $\mathcal{O}(nd^2)$ arithmetic and $\mathcal{O}(d^2)$ stored entries.

The learned $R_1$ and $R_2$ rotations are absorbed into adjacent linear weights and therefore introduce no additional online transformation. The activation-side $R_4$ remains online and is implemented as
\begin{equation}
R_4
=
H\prod_{i=1}^{K_4}P(\mathbf v_{4,i}),
\end{equation}
where $H$ is the fixed normalized Hadamard operator used by the matched implementation, satisfying $H^\top H=I$, and is applied by its FHT routine without materializing a dense matrix. For $n$ tokens and gated-MLP width $d_f$, the FHT requires $\mathcal{O}(nd_f\log d_f)$ arithmetic, while the Householder chain requires approximately $2nK_4d_f$ multiply-adds. Under the fixed-depth setting used throughout this work, the total asymptotic complexity is therefore
\begin{equation}
C_{R_4}(n)
:=
\mathcal{O}(nd_f\log d_f).
\label{eq:r4_total_cost}
\end{equation}
Relative to the fixed-Hadamard baseline, the learned component adds approximately
\begin{equation}
2nK_4d_f
\label{eq:r4_incremental_cost}
\end{equation}
multiply-adds and stores $K_4d_f$ scalar entries. In contrast, a dense learned online rotation requires $\mathcal{O}(nd_f^2)$ arithmetic and $\mathcal{O}(d_f^2)$ storage.

Under the operation-count convention used in Figure~\ref{fig:intro_motivation}, we count the FHT as $nd_f\log_2 d_f$ operations and the Householder chain as $2nK_4d_f$ operations. The resulting dense-to-structured ratio is
\begin{equation}
\frac{nd_f^2}
{nd_f\log_2 d_f+2nK_4d_f}
=
\frac{d_f}
{\log_2 d_f+2K_4}.
\label{eq:r4_operation_reduction}
\end{equation}
For Llama-3-8B, $d_f=14{,}336$ and $K_4=4$, yielding a ratio of approximately $657$, which we report as $650\times$ in Figure~\ref{fig:intro_motivation}.

These expressions characterize arithmetic and storage. Table~\ref{tab:measured_efficiency} reports measured latency and peak memory, which also reflect kernel fusion, memory traffic, tensor shape, and hardware utilization.

\appsection{Additional Experimental Analyses}{app:focusedexp}
\vspace{-1ex}

This appendix expands the component studies in Section~\ref{sec:componentanalysis}. It reports task-level component results, controlled ablations of the $R_4$ objective and calibration procedure, the effect of the $R_2$ reflection depth, and the $R_1$ base comparison for Llama-3-70B. Appendix~\ref{app:complete_results} provides detailed task- and corpus-level results for the evaluated Llama models, except that task-level results for Llama-3-70B appear in Table~\ref{tab:l3_70b_task_main}.

\vspace{-1ex}
\appsubsection{Component Ablation and Task-Level Results}{app:componentdetail}
\vspace{-1ex}

Table~\ref{tab:componentmain} in Section~\ref{sec:componentanalysis} reports the aggregate component ablation. The rows follow a cumulative construction from the matched DartQuant baseline: a checkmark indicates that the corresponding DartQuant rotation is replaced by the proposed learned rotation, while an unmarked site retains the DartQuant configuration rather than removing the rotation.

\begin{table}[!htbp]
\caption{
\textbf{Task-level component analysis on Llama-3-8B under W4A4KV4, corresponding to
Table~\ref{tab:componentmain}.} PPL is averaged over WikiText-2, PTB, and C4.
Best and second-best results are bolded and underlined, respectively.
}
\label{tab:componentdetail}

\centering
\scriptsize
\setlength{\tabcolsep}{3.0pt}
\renewcommand{\arraystretch}{1.22}

\resizebox{0.90\textwidth}{!}{%
\begin{tabular}{@{}c*{11}{c}@{}}
\toprule
Configuration
& WG
& SIQA
& PIQA
& OBQA
& LAMB.
& HS
& ARC-E
& ARC-C
& MMLU
& PPL
& Avg.
\\
\midrule

DartQuant
& 69.53
& \textbf{45.50}
& 76.82
& \underline{43.80}
& 71.22
& 75.23
& 71.42
& 46.08
& \textbf{54.76}
& 10.88
& 61.60
\\

MirrorQuant-$R_1$
& 69.69
& 44.88
& \underline{78.35}
& 41.80
& \textbf{71.92}
& \textbf{75.88}
& 73.65
& 48.04
& 53.05
& 10.87
& 61.92
\\

MirrorQuant-$R_{1,2}$
& \underline{70.24}
& \underline{45.45}
& \textbf{78.40}
& \textbf{44.40}
& \underline{71.86}
& 75.51
& \underline{75.84}
& \underline{48.21}
& 51.15
& \underline{10.83}
& \underline{62.34}
\\

\rowcolor{softviolet}
\textbf{\method{}}
& \textbf{71.43}
& 45.39
& 77.09
& 43.40
& 71.24
& \underline{75.52}
& \textbf{76.47}
& \textbf{49.32}
& \underline{53.56}
& \textbf{10.79}
& \textbf{62.60}
\\
\bottomrule
\end{tabular}%
}
\end{table}

Table~\ref{tab:componentdetail} expands this ablation across its nine zero-shot tasks and reports average PPL over WikiText-2, PTB, and C4. MirrorQuant-$R_1$ replaces only DartQuant's residual rotation, MirrorQuant-$R_{1,2}$ replaces both foldable rotations, and the complete \method{} additionally enables the learned online MLP rotation $R_4$. WG, SIQA, PIQA, OBQA, LAMB., HS, and ARC-E/C abbreviate WinoGrande, SocialIQA, PhysicalIQA, OpenBookQA, LAMBADA, HellaSwag, and ARC-Easy/Challenge, respectively. The complete configuration uses $K_1=K_2=K_4=4$.

\vspace{-1ex}
\FloatBarrier
\paragraph{$R_4$ objective and calibration ablation.}
Table~\ref{tab:r4_objective_cache_ablation} isolates three design choices in learning the online $R_4$: the projection-guided objective, regeneration of the calibration cache after fixing the upstream rotations, and the truncated projection metric. All configurations use the same Llama-3-8B checkpoint, W4A4KV4 quantization setting, calibration data, and optimization schedule.

\begin{table*}[!ht]
\centering
\caption{\textbf{Ablation of the $R_4$ objective, calibration cache, and projection metric on Llama-3-8B under W4A4KV4.} PPL is reported on WikiText-2, PTB, and C4, with the mean taken over the three corpora. Zero-shot accuracy is averaged over the nine downstream tasks. Row D is the default \method{} configuration. All results use seed 0. Rows A, C, and D use W16A4 during cache construction. All rows are evaluated at W4A4KV4.}
\label{tab:r4_objective_cache_ablation}
\scriptsize
\setlength{\tabcolsep}{3.5pt}
\renewcommand{\arraystretch}{1.25}

\resizebox{0.96\textwidth}{!}{%
\begin{tabular}{@{}ccccccccc@{}}
\toprule
ID
& Objective
& $R_4$ cache
& Projection metric
& WikiText-2
& PTB
& C4
& Mean PPL $\downarrow$
& 0-shot$_9$ $\uparrow$ \\
\midrule
A
& Reconstruction
& Regenerated
& --
& 7.40
& 12.96
& 12.01
& 10.79
& 62.22 \\
B
& Reconstruction $+$ projection
& Stale (W16A16)
& Truncated $G_\ell$
& 7.44
& 13.13
& 12.06
& 10.88
& 62.43 \\
C
& Reconstruction $+$ projection
& Regenerated
& Full $\widetilde{W}_{\mathrm{down},\ell}$
& 7.39
& 12.96
& 12.02
& 10.79
& 62.65 \\
D
& Reconstruction $+$ projection
& Regenerated (W16A4)
& Truncated $G_\ell$
& 7.40
& 12.98
& 11.99
& 10.79
& 62.60 \\

E
& Reconstruction $+$ projection
& Regenerated (W4A4, GPTQ)
& Truncated $G_\ell$
& 7.38
& 12.96
& 12.00
& 10.78
& 62.65 \\
\bottomrule
\end{tabular}%
}

\vspace{1.4ex}

\resizebox{0.80\textwidth}{!}{%
\begin{tabular}{@{}ccccccccccc@{}}
\toprule
ID
& WG
& SIQA
& PIQA
& OBQA
& LAMB.
& HS
& ARC-E
& ARC-C
& MMLU
& Avg. $\uparrow$ \\
\midrule
A
& 69.80
& 46.37
& 77.53
& 43.00
& 71.55
& 75.53
& 73.78
& 48.21
& 54.21
& 62.22 \\
B
& 70.26
& 45.19
& 77.48
& 42.00
& 71.26
& 74.89
& 77.15
& 49.23
& 54.45
& 62.43 \\
C
& 69.61
& 44.42
& 78.73
& 44.40
& 71.78
& 75.54
& 75.08
& 50.26
& 54.03
& 62.65 \\
D
& 71.43
& 45.39
& 77.09
& 43.40
& 71.24
& 75.52
& 76.47
& 49.32
& 53.56
& 62.60 \\

E
& 70.52
& 44.71
& 78.21
& 44.29
& 71.30
& 75.36
& 75.45
& 49.84
& 54.18
& 62.65 \\
\bottomrule
\end{tabular}%
}
\end{table*}

Relative to reconstruction alone, the complete configuration increases 0-shot$_9$ accuracy from $62.22$ to $62.60$ while retaining the same mean PPL of $10.79$. Using a stale cache increases mean PPL to $10.88$ and reduces accuracy to $62.43$, supporting regeneration of the calibration representations after the upstream configuration is fixed. Finally, the full and truncated projection metrics obtain $10.79/62.65$ and $10.79/62.60$ in mean PPL/accuracy, respectively. Thus, in this controlled seed-0 experiment, the truncated metric preserves mean PPL to the reported precision with only a $0.05$-point difference in average accuracy relative to the full projection.

Rows D and E hold the truncated projection objective and refreshed-cache procedure fixed and vary upstream weight precision. W4 during cache generation reduces mean PPL from $10.79$ to $10.78$ and increases 0-shot$_9$ from $62.60\%$ to $62.65\%$. The additional cost is in Stage-II cache construction, where GPTQ quantizes the upstream weights for the collection pass. Given the small additional gain, the default uses W16A4 during cache generation.

\appsubsection{$R_2$ Reflection-Depth Ablation}{app:r2depth}

We vary the even Householder depth $K_2\in\{2,4,6,8\}$ for $R_2$ on Llama-3-8B under W4A4KV4 using the MirrorQuant-$R_{1,2}$ configuration, keeping $R_4$ as the fixed FHT and all other rotation settings unchanged. Consecutive reflection pairs use the same near-base initialization rule and seed, so all configurations start near the same selected base. Table~\ref{tab:r2depth} shows that the nine-task average increases from $62.14$ at $K_2=2$ to its highest value of $62.34$ at $K_2=4$. Increasing the depth to 6 or 8 provides no further gain in this setting, supporting $K_2=4$ as the default budget.

\begin{table}[!ht]
\caption{\textbf{Effect of Householder depth $K_2$ on Llama-3-8B under W4A4KV4.} Consecutive reflection pairs use the same near-base initialization rule and seed, with all other rotation settings fixed. Best and second-best results are bolded
and underlined, respectively; ties share formatting.}
\label{tab:r2depth}
\centering
\scriptsize
\setlength{\tabcolsep}{2.7pt}
\renewcommand{\arraystretch}{1.08}
\resizebox{0.75\textwidth}{!}{%
\begin{tabular}{@{}ccccccccccc@{}}
\toprule
$K_2$
& WG & SIQA & PIQA & OBQA & LAMB. & HS
& ARC-E & ARC-C & MMLU & Avg. \\
\midrule
2
& \textbf{71.43} & \textbf{46.62} & 77.04 & 42.60
& 70.64 & \textbf{75.65} & 73.74 & 47.70
& \underline{53.88} & \underline{62.14} \\
4
& \underline{70.24} & 45.45 & \textbf{78.40}
& \textbf{44.40} & \textbf{71.86} & 75.51
& \underline{75.84} & \underline{48.21} & 51.15
& \textbf{62.34} \\
6
& 69.46 & 45.14 & \underline{77.58} & 43.20
& \underline{71.53} & \underline{75.61} & \textbf{75.97} & 46.25
& 53.62 & 62.04 \\
8
& 69.78 & \underline{45.96} & 76.22 & \underline{43.80}
& 70.99 & 75.16 & 72.77 & \textbf{48.63}
& \textbf{54.32} & 61.96 \\
\bottomrule
\end{tabular}%
}
\end{table}

\FloatBarrier
\appsubsection{$R_1$ Base Sensitivity and Progressive Construction}{app:basesensitivity}

For Llama-3-70B, we pre-specify the $R_1$ from the matched DartQuant configuration as the fixed base independently of downstream task results. This largest-scale protocol is designed to evaluate whether the proposed Householder corrections provide additional gains over a strong existing rotation without relearning its base. Table~\ref{tab:basesensitivity} subsequently provides a post-hoc sensitivity analysis of this protocol choice; it is not used to select the reported configuration. All rows share the same optimization samples, quantizer, and evaluation pipeline. Accordingly, the comparison in Panel (b) measures the learned Householder correction conditional on the fixed base and does not attribute the base-construction cost to \method{}.

\begin{table}[!htbp]
\caption{
\textbf{Controlled analysis of the $R_1$ base and the progressive construction of \method{} on Llama-3-70B under W4A4KV4.} Panel (a) reports a post-hoc sensitivity comparison between two fixed bases using the complete method. Panel (b) fixes the DartQuant base and progressively introduces the proposed rotation-learning stages. All values are nine-task zero-shot accuracies (\%). }
\label{tab:basesensitivity}

\centering
\footnotesize
\setlength{\tabcolsep}{5.0pt}
\renewcommand{\arraystretch}{1.06}

\begin{tabular}{@{}llc@{}}
\toprule
$R_1$ base
& Rotation configuration
& 0-shot$_9$ $\uparrow$ \\
\midrule

\multicolumn{3}{@{}l}{\textit{(a) Post-hoc sensitivity to the $R_1$ base}} \\[1pt]
Hadamard
& \method{}
& 67.59 \\
DartQuant
& \method{}
& \textbf{69.21} \\

\midrule

\multicolumn{3}{@{}l}{\textit{(b) Progressive construction with the DartQuant base}} \\[1pt]
DartQuant
& DartQuant baseline
& 68.35 \\
DartQuant
& Fixed DartQuant $R_1$ $+$ projection-guided $R_2$
& 68.75 \\
DartQuant
& Learned $R_1$ and $R_2$
& \underline{68.95} \\
\rowcolor{softviolet}
\textbf{DartQuant}
& \textbf{\method{} with learned $R_4$}
& \textbf{69.21} \\

\bottomrule
\end{tabular}
\end{table}

Under W4A4KV4, the default Hadamard base yields $68.71\%$ on Llama-2-70B versus $68.33\%$ for DartQuant (Table~\ref{tab:mainresults}), and $67.59\%$ on Llama-3-70B versus $68.35\%$ for DartQuant. In the shared-base Llama-3-70B run, only the fixed $R_1$ base comes from DartQuant. In Panel (b), learning the projection-guided $R_2$ raises accuracy to $68.75\%$. Learning both the $R_1$ correction and $R_2$ yields $68.95\%$, and adding the learned online $R_4$ at fixed $R_1/R_2$ contributes another $0.26$ percentage points, bringing accuracy to $69.21\%$.

Constructing the DartQuant-derived $R_1$ base adds approximately $5\%$ relative to the GPU-hours of the subsequent \method{} calibration stage alone, for a first-run total of approximately $1.05$ times that stage.

\appsection{Detailed Llama Task- and Corpus-Level Results}{app:complete_results}

Table~\ref{tab:mainresults} summarizes the Llama results. For Llama-3-70B, Table~\ref{tab:l3_70b_task_main} reports task-level accuracy and Table~\ref{tab:full_l3_70b_ppl} reports perplexity by corpus. The remaining tables pair task-level accuracy with corpus-level perplexity for Llama-2-7B (Tables~\ref{tab:full_l2_7b_acc} and~\ref{tab:full_l2_7b_ppl}), Llama-2-13B (Tables~\ref{tab:full_l2_13b_acc} and~\ref{tab:full_l2_13b_ppl}), Llama-2-70B (Tables~\ref{tab:full_l2_70b_acc} and~\ref{tab:full_l2_70b_ppl}), and Llama-3-8B (Tables~\ref{tab:full_l3_8b_acc} and~\ref{tab:full_l3_8b_ppl}). All results follow the protocol in Appendix~\ref{app:evaluationprotocol}.

\makeatletter \setlength{\@fptop}{0pt} \makeatother

\begin{table*}[!p]
\caption{Complete zero-shot results on Llama-2-7B. All values are accuracies (\%); higher is better. Best and second-best quantized results in each setting are shown in bold and underlined, respectively.}
\label{tab:full_l2_7b_acc}
\centering
\scriptsize
\setlength{\tabcolsep}{3.0pt}
\renewcommand{\arraystretch}{0.85}
\resizebox{1.00\textwidth}{!}{%
\begin{tabular}{@{}*{12}{c}@{}}
\toprule
Bits & \multirow[c]{2}{*}{Method} & \multirow[c]{2}{*}{WG} & \multirow[c]{2}{*}{SIQA} & \multirow[c]{2}{*}{PIQA} & \multirow[c]{2}{*}{OBQA} & \multirow[c]{2}{*}{LAMB.} & \multirow[c]{2}{*}{HS} & \multirow[c]{2}{*}{ARC-E} & \multirow[c]{2}{*}{ARC-C} & \multirow[c]{2}{*}{MMLU} & \multirow[c]{2}{*}{Avg.}\\[-0.25ex]
(W-A-KV) & & & & & & & & & & & \\
\midrule
16-16-16 & Full precision & 69.06 & 46.16 & 79.05 & 44.20 & 73.90 & 76.02 & 74.54 & 46.33 & 41.21 & 61.16\\
\midrule
\multirow[c]{8}{*}{4-4-4} & RTN & 48.54 & 34.54 & 51.63 & 24.20 & 0.80 & 27.95 & 28.96 & 24.66 & 23.96 & 29.47\\
 & SmoothQuant & 46.17 & 34.60 & 50.71 & 25.20 & 1.53 & 28.17 & 29.63 & 24.83 & 23.71 & 29.39\\
 & GPTQ & 50.67 & 33.67 & 53.59 & 24.60 & 1.53 & 28.26 & 29.00 & 25.00 & 23.24 & 29.95\\
 & QuaRot & 64.96 & \underline{44.68} & 75.90 & 39.00 & 67.81 & 71.67 & 69.70 & 40.78 & 32.29 & 56.31\\
 & SpinQuant & 63.85 & 42.43 & \underline{77.09} & 39.20 & 68.48 & 71.93 & 70.08 & 41.98 & 33.49 & 56.50\\
 & OSTQuant & \underline{66.22} & 42.68 & 76.88 & 40.20 & 69.36 & 72.76 & \textbf{72.56} & 40.96 & 33.62 & 57.25\\
 & DartQuant & 65.43 & \textbf{45.70} & 76.88 & \underline{41.40} & \underline{70.79} & \textbf{73.54} & \underline{70.96} & \underline{43.34} & \underline{34.35} & \underline{58.04}\\
\rowcolor{softviolet}
\cellcolor{white}  & \textbf{\method{}} & \textbf{67.17} & 44.27 & \textbf{77.69} & \textbf{42.40} & \textbf{71.61} & \underline{73.48} & 70.66 & \textbf{43.69} & \textbf{36.21} & \textbf{58.58}\\
\midrule
\multirow[c]{8}{*}{4-4-16} & RTN & 48.93 & 33.88 & 54.30 & 23.60 & 1.14 & 28.11 & 28.03 & 24.66 & 24.04 & 29.63\\
 & SmoothQuant & 49.17 & 34.75 & 54.52 & 23.80 & 2.02 & 28.43 & 29.34 & 23.04 & 23.36 & 29.83\\
 & GPTQ & 49.96 & 34.34 & 53.05 & 24.20 & 1.84 & 28.06 & 29.04 & 24.57 & 23.12 & 29.80\\
 & QuaRot & 63.77 & 44.11 & 77.20 & 40.00 & 69.78 & 72.44 & 69.87 & 42.49 & 33.25 & 56.99\\
 & SpinQuant & 63.61 & 41.15 & 73.78 & 36.40 & 67.32 & 71.24 & 66.12 & 40.10 & 32.32 & 54.67\\
 & OSTQuant & 65.43 & 44.32 & 77.09 & \underline{40.20} & 71.36 & \textbf{73.65} & \textbf{73.99} & 41.81 & 33.89 & 57.97\\
 & DartQuant & \textbf{67.40} & \textbf{45.14} & \textbf{77.69} & \underline{40.20} & \underline{71.80} & 73.54 & 70.92 & \underline{42.75} & \underline{34.01} & \underline{58.16}\\
\rowcolor{softviolet}
\cellcolor{white}  & \textbf{\method{}} & \underline{67.09} & \underline{45.09} & \underline{77.53} & \textbf{43.40} & \textbf{72.19} & \underline{73.62} & \underline{71.21} & \textbf{44.20} & \textbf{35.92} & \textbf{58.92}\\
\midrule
\multirow[c]{8}{*}{4-8-16} & RTN & 65.98 & 43.76 & 77.75 & 43.60 & 71.57 & 73.59 & 69.40 & \textbf{45.73} & 34.49 & 58.43\\
 & SmoothQuant & 67.88 & 43.76 & 77.91 & 43.00 & 71.28 & 74.31 & 71.04 & 44.45 & 37.38 & 59.00\\
 & GPTQ & 66.30 & 43.65 & 77.75 & 41.40 & 71.28 & 74.65 & 71.59 & \underline{45.39} & 37.34 & 58.82\\
 & QuaRot & 68.67 & 45.65 & 78.13 & 42.40 & 73.51 & 74.67 & 72.81 & 43.60 & 38.06 & 59.72\\
 & SpinQuant & 68.75 & 45.24 & \underline{78.62} & \underline{44.20} & 73.67 & \textbf{75.06} & \underline{73.91} & 45.14 & \textbf{41.04} & \textbf{60.63}\\
 & OSTQuant & \underline{68.82} & 45.09 & 78.56 & 43.40 & \underline{74.09} & 74.95 & \textbf{76.09} & 43.60 & 38.86 & 60.38\\
 & DartQuant & \textbf{69.30} & \underline{45.70} & 78.51 & 42.00 & 73.70 & 74.94 & 73.86 & 43.86 & 36.75 & 59.85\\
\rowcolor{softviolet}
\cellcolor{white}  & \textbf{\method{}} & 68.43 & \textbf{46.11} & \textbf{78.84} & \textbf{44.60} & \textbf{74.15} & \underline{74.98} & 73.86 & 44.88 & \underline{39.40} & \underline{60.58}\\
\bottomrule
\end{tabular}%
}
\vspace{0.5em}

\caption{Complete perplexity results on Llama-2-7B. Mean is the arithmetic mean over WikiText-2, PTB, and C4; lower is better. Best and second-best quantized results in each setting are shown in bold and underlined, respectively.}
\label{tab:full_l2_7b_ppl}
\centering
\scriptsize
\setlength{\tabcolsep}{5.8pt}
\renewcommand{\arraystretch}{0.85}
\resizebox{0.75\textwidth}{!}{%
\begin{tabular}{@{}*{6}{c}@{}}
\toprule
Bits & \multirow[c]{2}{*}{Method} & \multirow[c]{2}{*}{WikiText-2} & \multirow[c]{2}{*}{PTB} & \multirow[c]{2}{*}{C4} & \multirow[c]{2}{*}{Mean}\\[-0.25ex]
(W-A-KV) & & & & & \\
\midrule
16-16-16 & Full precision & 5.47 & 37.91 & 7.26 & 16.88\\
\midrule
\multirow[c]{8}{*}{4-4-4} & RTN & 509.11 & 8121.84 & 580.80 & 3070.58\\
 & SmoothQuant & 696.09 & 28583.66 & 654.57 & 9978.11\\
 & GPTQ & 695.32 & 33506.11 & 644.18 & 11615.20\\
 & QuaRot & 6.33 & 75.18 & 8.68 & 30.06\\
 & SpinQuant & 6.45 & 55.49 & 8.86 & 23.60\\
 & OSTQuant & \underline{5.99} & 47.16 & \underline{8.18} & 20.44\\
 & DartQuant & \textbf{5.98} & \underline{45.35} & \textbf{8.13} & \underline{19.82}\\
\rowcolor{softviolet}
\cellcolor{white}  & \textbf{\method{}} & \underline{5.99} & \textbf{44.16} & \textbf{8.13} & \textbf{19.43}\\
\midrule
\multirow[c]{8}{*}{4-4-16} & RTN & 433.17 & 7256.03 & 517.23 & 2735.48\\
 & SmoothQuant & 591.90 & 33112.47 & 638.39 & 11447.59\\
 & GPTQ & 554.49 & 32761.27 & 592.85 & 11302.87\\
 & QuaRot & 6.14 & 47.75 & 8.40 & 20.76\\
 & SpinQuant & 6.45 & 48.61 & 8.82 & 21.29\\
 & OSTQuant & 5.95 & 45.51 & \underline{8.11} & 19.86\\
 & DartQuant & \underline{5.94} & \underline{43.51} & \textbf{8.04} & \underline{19.16}\\
\rowcolor{softviolet}
\cellcolor{white}  & \textbf{\method{}} & \textbf{5.93} & \textbf{42.47} & \textbf{8.04} & \textbf{18.81}\\
\midrule
\multirow[c]{8}{*}{4-8-16} & RTN & 6.45 & 46.17 & 8.58 & 20.40\\
 & SmoothQuant & 7.68 & 9515.18 & 8.41 & 3177.09\\
 & GPTQ & 8.75 & 11823.55 & 8.48 & 3946.93\\
 & QuaRot & \textbf{5.60} & 40.76 & 7.56 & 17.97\\
 & SpinQuant & \textbf{5.60} & \underline{39.07} & \textbf{7.51} & \underline{17.39}\\
 & OSTQuant & \underline{5.61} & 40.41 & \underline{7.54} & 17.85\\
 & DartQuant & \underline{5.61} & 40.38 & \underline{7.54} & 17.84\\
\rowcolor{softviolet}
\cellcolor{white}  & \textbf{\method{}} & \underline{5.61} & \textbf{38.73} & \underline{7.54} & \textbf{17.29}\\
\bottomrule
\end{tabular}%
}
\end{table*}
\clearpage

\begin{table*}[!p]
\caption{Complete zero-shot results on Llama-2-13B. All values are accuracies (\%); higher is better. Best and second-best quantized results in each setting are shown in bold and underlined, respectively.}
\label{tab:full_l2_13b_acc}
\centering
\scriptsize
\setlength{\tabcolsep}{3.0pt}
\renewcommand{\arraystretch}{0.85}
\resizebox{1.00\textwidth}{!}{%
\begin{tabular}{@{}*{12}{c}@{}}
\toprule
Bits & \multirow[c]{2}{*}{Method} & \multirow[c]{2}{*}{WG} & \multirow[c]{2}{*}{SIQA} & \multirow[c]{2}{*}{PIQA} & \multirow[c]{2}{*}{OBQA} & \multirow[c]{2}{*}{LAMB.} & \multirow[c]{2}{*}{HS} & \multirow[c]{2}{*}{ARC-E} & \multirow[c]{2}{*}{ARC-C} & \multirow[c]{2}{*}{MMLU} & \multirow[c]{2}{*}{Avg.}\\[-0.25ex]
(W-A-KV) & & & & & & & & & & & \\
\midrule
16-16-16 & Full precision & 72.14 & 47.39 & 80.52 & 45.20 & 76.73 & 79.38 & 77.44 & 49.15 & 50.53 & 64.28\\
\midrule
\multirow[c]{8}{*}{4-4-4} & RTN & 48.38 & 34.24 & 51.03 & 24.40 & 0.10 & 27.03 & 25.84 & 25.68 & 23.95 & 28.96\\
 & SmoothQuant & 47.28 & 34.80 & 48.53 & 23.20 & 0.02 & 27.21 & 26.43 & 27.22 & 22.93 & 28.62\\
 & GPTQ & 52.41 & 34.34 & 50.33 & 24.80 & 0.14 & 27.54 & 27.57 & 24.83 & 23.30 & 29.47\\
 & QuaRot & 67.48 & 44.17 & 77.86 & \underline{43.80} & 71.16 & 75.20 & 72.77 & 44.54 & 43.09 & 60.01\\
 & SpinQuant & 69.14 & 44.32 & \textbf{78.94} & 42.60 & 73.63 & 75.70 & 74.28 & \underline{46.08} & 44.45 & 61.02\\
 & OSTQuant & 69.22 & 44.78 & 78.45 & \textbf{44.60} & \textbf{75.45} & 76.80 & \underline{76.27} & 45.90 & \underline{45.76} & \underline{61.91}\\
 & DartQuant & \underline{70.88} & \underline{45.34} & 78.78 & 43.60 & 74.66 & \underline{76.81} & 74.54 & \underline{46.08} & 45.73 & 61.82\\
\rowcolor{softviolet}
\cellcolor{white}  & \textbf{\method{}} & \textbf{70.96} & \textbf{46.52} & \underline{78.89} & \textbf{44.60} & \underline{75.18} & \textbf{76.95} & \textbf{76.85} & \textbf{48.21} & \textbf{46.99} & \textbf{62.79}\\
\midrule
\multirow[c]{8}{*}{4-4-16} & RTN & 50.43 & 35.16 & 50.54 & 26.80 & 0.14 & 27.15 & 26.94 & 25.60 & 23.49 & 29.58\\
 & SmoothQuant & 49.33 & 34.90 & 48.86 & 25.60 & 0.17 & 27.26 & 26.22 & 27.90 & 23.43 & 29.30\\
 & GPTQ & 49.72 & 34.80 & 49.24 & 27.20 & 0.08 & 27.49 & 27.65 & 25.68 & 24.04 & 29.54\\
 & QuaRot & 69.22 & 44.17 & 78.94 & 43.20 & 73.06 & 76.39 & 73.15 & 46.50 & \underline{45.48} & 61.12\\
 & SpinQuant & \underline{69.77} & 43.60 & 77.42 & 42.00 & 72.31 & 75.05 & 71.68 & 44.71 & 44.54 & 60.12\\
 & OSTQuant & 68.43 & 45.55 & \underline{79.16} & \underline{44.40} & \textbf{76.29} & 76.70 & \underline{76.33} & 45.82 & 45.04 & 61.97\\
 & DartQuant & 69.69 & \underline{46.01} & \textbf{79.49} & 43.40 & 74.58 & \underline{77.21} & 74.71 & \underline{47.95} & 45.06 & \underline{62.01}\\
\rowcolor{softviolet}
\cellcolor{white}  & \textbf{\method{}} & \textbf{69.85} & \textbf{46.06} & 78.89 & \textbf{45.20} & \underline{75.33} & \textbf{77.45} & \textbf{76.81} & \textbf{48.38} & \textbf{47.74} & \textbf{62.86}\\
\midrule
\multirow[c]{8}{*}{4-8-16} & RTN & 70.64 & 44.42 & 79.33 & 45.00 & 73.70 & 76.85 & 73.27 & 47.95 & 46.85 & 62.00\\
 & SmoothQuant & 71.59 & 45.75 & 79.11 & \underline{45.20} & 76.25 & 76.39 & 73.23 & 47.35 & 47.89 & 62.53\\
 & GPTQ & 71.51 & 45.39 & 78.78 & 45.00 & 75.80 & 76.78 & 73.57 & 48.29 & 47.36 & 62.50\\
 & QuaRot & 71.59 & 46.52 & \textbf{79.98} & 44.00 & 76.32 & 78.51 & 75.55 & 46.76 & 48.68 & 63.10\\
 & SpinQuant & \textbf{72.06} & 46.21 & 79.82 & \textbf{45.80} & \underline{76.52} & \underline{78.67} & 76.64 & 48.46 & \underline{49.72} & \underline{63.77}\\
 & OSTQuant & 71.51 & 46.01 & \underline{79.92} & 44.20 & \textbf{77.61} & 78.23 & \textbf{77.37} & 48.38 & \textbf{49.83} & 63.67\\
 & DartQuant & \underline{71.90} & \underline{46.88} & 79.76 & 45.00 & 76.25 & 78.30 & 76.98 & \underline{48.63} & 49.39 & 63.68\\
\rowcolor{softviolet}
\cellcolor{white}  & \textbf{\method{}} & 71.51 & \textbf{46.98} & 79.60 & \underline{45.20} & 76.48 & \textbf{78.89} & \underline{77.23} & \textbf{48.98} & 49.20 & \textbf{63.79}\\
\bottomrule
\end{tabular}%
}
\vspace{0.5em}

\caption{Complete perplexity results on Llama-2-13B. Mean is the arithmetic mean over WikiText-2, PTB, and C4; lower is better. Best and second-best quantized results in each setting are shown in bold and underlined, respectively.}
\label{tab:full_l2_13b_ppl}
\centering
\scriptsize
\setlength{\tabcolsep}{5.8pt}
\renewcommand{\arraystretch}{0.85}
\resizebox{0.75\textwidth}{!}{%
\begin{tabular}{@{}*{6}{c}@{}}
\toprule
Bits & \multirow[c]{2}{*}{Method} & \multirow[c]{2}{*}{WikiText-2} & \multirow[c]{2}{*}{PTB} & \multirow[c]{2}{*}{C4} & \multirow[c]{2}{*}{Mean}\\[-0.25ex]
(W-A-KV) & & & & & \\
\midrule
16-16-16 & Full precision & 4.88 & 50.94 & 6.73 & 20.85\\
\midrule
\multirow[c]{8}{*}{4-4-4} & RTN & 1137.94 & 3737.47 & 1091.70 & 1989.04\\
 & SmoothQuant & 1088.82 & 3352.04 & 1432.78 & 1957.88\\
 & GPTQ & 1292.76 & 3367.65 & 1795.44 & 2151.95\\
 & QuaRot & 5.61 & 63.85 & 7.85 & 25.77\\
 & SpinQuant & 5.53 & 58.87 & 7.74 & 24.05\\
 & OSTQuant & \underline{5.28} & 58.02 & 7.37 & 23.56\\
 & DartQuant & 5.29 & \underline{57.89} & \underline{7.36} & \underline{23.51}\\
\rowcolor{softviolet}
\cellcolor{white}  & \textbf{\method{}} & \textbf{5.25} & \textbf{55.85} & \textbf{7.32} & \textbf{22.81}\\
\midrule
\multirow[c]{8}{*}{4-4-16} & RTN & 1311.05 & 3605.48 & 1503.78 & 2140.10\\
 & SmoothQuant & 1584.82 & 3563.99 & 2119.79 & 2422.87\\
 & GPTQ & 1942.09 & 3678.60 & 2577.51 & 2732.73\\
 & QuaRot & 5.43 & 61.45 & 7.58 & 24.82\\
 & SpinQuant & 5.57 & 59.20 & 7.87 & 24.21\\
 & OSTQuant & \underline{5.24} & \underline{57.43} & 7.35 & \underline{23.34}\\
 & DartQuant & 5.25 & 57.50 & \underline{7.31} & 23.35\\
\rowcolor{softviolet}
\cellcolor{white}  & \textbf{\method{}} & \textbf{5.21} & \textbf{55.23} & \textbf{7.27} & \textbf{22.57}\\
\midrule
\multirow[c]{8}{*}{4-8-16} & RTN & 5.45 & 61.37 & 7.49 & 24.77\\
 & SmoothQuant & 5.23 & 59.35 & 7.33 & 23.97\\
 & GPTQ & 5.24 & 56.84 & 7.36 & 23.15\\
 & QuaRot & \underline{5.01} & 53.66 & 6.94 & 21.87\\
 & SpinQuant & \textbf{4.99} & \underline{53.48} & \underline{6.92} & \underline{21.80}\\
 & OSTQuant & \textbf{4.99} & 53.85 & 6.93 & 21.92\\
 & DartQuant & \textbf{4.99} & 53.62 & 6.93 & 21.85\\
\rowcolor{softviolet}
\cellcolor{white}  & \textbf{\method{}} & \textbf{4.99} & \textbf{51.84} & \textbf{6.90} & \textbf{21.24}\\
\bottomrule
\end{tabular}%
}
\end{table*}
\clearpage

\begin{table*}[!p]
\caption{Complete zero-shot results on Llama-2-70B. All values are accuracies (\%); higher is better. Best and second-best quantized results in each setting are shown in bold and underlined, respectively.}
\label{tab:full_l2_70b_acc}
\centering
\scriptsize
\setlength{\tabcolsep}{3.0pt}
\renewcommand{\arraystretch}{0.85}
\resizebox{1.00\textwidth}{!}{%
\begin{tabular}{@{}*{12}{c}@{}}
\toprule
Bits & \multirow[c]{2}{*}{Method} & \multirow[c]{2}{*}{WG} & \multirow[c]{2}{*}{SIQA} & \multirow[c]{2}{*}{PIQA} & \multirow[c]{2}{*}{OBQA} & \multirow[c]{2}{*}{LAMB.} & \multirow[c]{2}{*}{HS} & \multirow[c]{2}{*}{ARC-E} & \multirow[c]{2}{*}{ARC-C} & \multirow[c]{2}{*}{MMLU} & \multirow[c]{2}{*}{Avg.}\\[-0.25ex]
(W-A-KV) & & & & & & & & & & & \\
\midrule
16-16-16 & Full precision & 77.98 & 49.13 & 82.75 & 48.80 & 79.58 & 83.80 & 81.02 & 57.51 & 65.20 & 69.53\\
\midrule
\multirow[c]{8}{*}{4-4-4} & RTN & 50.83 & 33.73 & 49.67 & 25.00 & 0.88 & 25.96 & 24.79 & 28.24 & 24.12 & 29.25\\
 & SmoothQuant & 51.30 & 34.14 & 50.00 & 27.20 & 0.29 & 26.14 & 26.64 & 26.96 & 24.11 & 29.64\\
 & GPTQ & 50.28 & 33.42 & 50.92 & 23.00 & 0.23 & 26.00 & 25.88 & 25.94 & 24.41 & 28.90\\
 & QuaRot & 75.61 & 47.65 & 80.96 & 47.40 & 78.85 & 81.63 & 77.95 & 54.27 & 60.30 & 67.18\\
 & SpinQuant & 75.53 & 47.03 & 81.28 & \underline{47.80} & 79.14 & 81.78 & 78.79 & 53.92 & 61.68 & 67.44\\
 & OSTQuant & \underline{76.58} & \textbf{48.21} & 82.32 & 46.60 & \underline{79.58} & 81.70 & \underline{80.51} & 56.23 & 61.28 & 68.11\\
 & DartQuant & \textbf{77.43} & \underline{48.06} & \underline{82.64} & 46.60 & 79.33 & \underline{82.23} & 79.84 & \underline{56.48} & \textbf{62.33} & \underline{68.33}\\
\rowcolor{softviolet}
\cellcolor{white}  & \textbf{\method{}} & 75.93 & 47.95 & \textbf{82.97} & \textbf{48.80} & \textbf{80.09} & \textbf{82.51} & \textbf{80.56} & \textbf{57.34} & \underline{62.26} & \textbf{68.71}\\
\midrule
\multirow[c]{8}{*}{4-4-16} & RTN & 48.46 & 33.52 & 51.03 & 24.40 & 0.12 & 26.32 & 25.67 & 28.24 & 23.76 & 29.06\\
 & SmoothQuant & 51.22 & 34.19 & 50.76 & 24.20 & 0.27 & 26.55 & 26.68 & 26.62 & 23.76 & 29.36\\
 & GPTQ & 49.09 & 33.78 & 49.84 & 25.20 & 0.27 & 25.73 & 26.09 & 26.79 & 24.25 & 29.00\\
 & QuaRot & 75.14 & 47.34 & 81.72 & \underline{47.40} & 79.20 & 81.92 & 78.66 & 53.07 & 60.79 & 67.25\\
 & SpinQuant & \textbf{76.72} & 47.08 & 82.05 & \underline{47.40} & 79.27 & 81.88 & 78.83 & 54.61 & 61.59 & 67.71\\
 & OSTQuant & \underline{76.24} & 47.95 & \underline{82.32} & 47.20 & 79.20 & 82.52 & 80.09 & 56.31 & \underline{62.78} & \underline{68.29}\\
 & DartQuant & 75.85 & \underline{48.00} & 82.26 & 46.40 & \underline{79.33} & \underline{82.63} & \underline{80.18} & \underline{56.48} & 62.53 & 68.18\\
\rowcolor{softviolet}
\cellcolor{white}  & \textbf{\method{}} & 75.61 & \textbf{48.36} & \textbf{82.70} & \textbf{48.00} & \textbf{79.82} & \textbf{82.89} & \textbf{81.10} & \textbf{56.91} & \textbf{62.95} & \textbf{68.70}\\
\midrule
\multirow[c]{8}{*}{4-8-16} & RTN & 77.03 & 46.62 & 80.96 & 48.00 & 78.69 & 81.53 & \underline{81.27} & \underline{58.28} & 60.75 & 68.13\\
 & SmoothQuant & 77.51 & 46.98 & 81.34 & 47.00 & 78.94 & 80.07 & 80.05 & 56.66 & 60.66 & 67.69\\
 & GPTQ & 76.87 & 46.32 & 81.01 & 46.60 & 79.51 & 80.20 & 79.67 & 56.14 & 60.39 & 67.41\\
 & QuaRot & 77.51 & 48.46 & 82.32 & \underline{49.20} & 79.90 & \underline{83.44} & 80.98 & 56.57 & \underline{64.43} & 69.20\\
 & SpinQuant & 77.58 & \underline{48.77} & 83.08 & 48.60 & \underline{80.05} & \textbf{83.52} & 80.85 & 57.59 & \textbf{64.46} & 69.39\\
 & OSTQuant & 77.66 & 48.72 & \underline{83.14} & 49.00 & 80.01 & 83.30 & 81.12 & 58.03 & 64.41 & 69.49\\
 & DartQuant & \textbf{77.82} & 48.62 & \textbf{83.35} & \textbf{49.40} & \textbf{80.19} & 83.16 & 80.81 & 58.11 & 64.39 & \underline{69.54}\\
\rowcolor{softviolet}
\cellcolor{white}  & \textbf{\method{}} & \underline{77.74} & \textbf{48.98} & 82.81 & 48.80 & \underline{80.05} & 83.38 & \textbf{81.44} & \textbf{58.62} & 64.30 & \textbf{69.57}\\
\bottomrule
\end{tabular}%
}
\vspace{0.5em}

\caption{Complete perplexity results on Llama-2-70B. Mean is the arithmetic mean over WikiText-2, PTB, and C4; lower is better. Best and second-best quantized results in each setting are shown in bold and underlined, respectively.}
\label{tab:full_l2_70b_ppl}
\centering
\scriptsize
\setlength{\tabcolsep}{5.8pt}
\renewcommand{\arraystretch}{0.85}
\resizebox{0.75\textwidth}{!}{%
\begin{tabular}{@{}*{6}{c}@{}}
\toprule
Bits & \multirow[c]{2}{*}{Method} & \multirow[c]{2}{*}{WikiText-2} & \multirow[c]{2}{*}{PTB} & \multirow[c]{2}{*}{C4} & \multirow[c]{2}{*}{Mean}\\[-0.25ex]
(W-A-KV) & & & & & \\
\midrule
16-16-16 & Full precision & 3.32 & 24.25 & 5.71 & 11.09\\
\midrule
\multirow[c]{8}{*}{4-4-4} & RTN & 2189.73 & 2339.50 & 1690.58 & 2073.27\\
 & SmoothQuant & 1950.74 & 1930.27 & 1588.00 & 1823.00\\
 & GPTQ & 2128.66 & 1890.06 & 1758.95 & 1925.89\\
 & QuaRot & 3.90 & 25.33 & 6.21 & 11.81\\
 & SpinQuant & 3.74 & 25.99 & 6.08 & 11.94\\
 & OSTQuant & \underline{3.67} & 25.30 & 6.03 & 11.67\\
 & DartQuant & \underline{3.67} & \underline{25.10} & \underline{6.01} & \underline{11.59}\\
\rowcolor{softviolet}
\cellcolor{white}  & \textbf{\method{}} & \textbf{3.65} & \textbf{24.96} & \textbf{6.00} & \textbf{11.54}\\
\midrule
\multirow[c]{8}{*}{4-4-16} & RTN & 2311.23 & 2093.37 & 1720.80 & 2041.80\\
 & SmoothQuant & 1527.98 & 1892.86 & 1429.77 & 1616.87\\
 & GPTQ & 1915.45 & 1895.39 & 1529.13 & 1779.99\\
 & QuaRot & 3.85 & 25.03 & 6.17 & 11.68\\
 & SpinQuant & 3.71 & \underline{24.90} & 6.04 & \underline{11.55}\\
 & OSTQuant & 3.65 & 26.28 & 6.01 & 11.98\\
 & DartQuant & \underline{3.64} & 25.03 & \underline{5.99} & \underline{11.55}\\
\rowcolor{softviolet}
\cellcolor{white}  & \textbf{\method{}} & \textbf{3.63} & \textbf{24.86} & \textbf{5.98} & \textbf{11.49}\\
\midrule
\multirow[c]{8}{*}{4-8-16} & RTN & 3.82 & 25.04 & 6.09 & 11.65\\
 & SmoothQuant & 3.77 & 25.61 & 6.12 & 11.83\\
 & GPTQ & 3.76 & 25.82 & 6.11 & 11.90\\
 & QuaRot & 3.42 & 24.38 & \underline{5.80} & 11.20\\
 & SpinQuant & \textbf{3.40} & 24.71 & \textbf{5.79} & 11.30\\
 & OSTQuant & \textbf{3.40} & 24.68 & \textbf{5.79} & 11.29\\
 & DartQuant & \underline{3.41} & \underline{24.37} & \textbf{5.79} & \underline{11.19}\\
\rowcolor{softviolet}
\cellcolor{white}  & \textbf{\method{}} & \underline{3.41} & \textbf{24.23} & \textbf{5.79} & \textbf{11.14}\\
\bottomrule
\end{tabular}%
}
\end{table*}
\clearpage

\begin{table*}[!p]
\caption{Complete zero-shot results on Llama-3-8B. All values are accuracies (\%); higher is better. Best and second-best quantized results in each setting are shown in bold and underlined, respectively.}
\label{tab:full_l3_8b_acc}
\centering
\scriptsize
\setlength{\tabcolsep}{3.0pt}
\renewcommand{\arraystretch}{0.85}
\resizebox{1.00\textwidth}{!}{%
\begin{tabular}{@{}*{12}{c}@{}}
\toprule
Bits & \multirow[c]{2}{*}{Method} & \multirow[c]{2}{*}{WG} & \multirow[c]{2}{*}{SIQA} & \multirow[c]{2}{*}{PIQA} & \multirow[c]{2}{*}{OBQA} & \multirow[c]{2}{*}{LAMB.} & \multirow[c]{2}{*}{HS} & \multirow[c]{2}{*}{ARC-E} & \multirow[c]{2}{*}{ARC-C} & \multirow[c]{2}{*}{MMLU} & \multirow[c]{2}{*}{Avg.}\\[-0.25ex]
(W-A-KV) & & & & & & & & & & & \\
\midrule
16-16-16 & Full precision & 73.32 & 47.19 & 80.96 & 45.00 & 75.63 & 79.14 & 77.82 & 53.24 & 62.06 & 66.04\\
\midrule
\multirow[c]{8}{*}{4-4-4} & RTN & 53.12 & 32.96 & 53.75 & 27.20 & 2.99 & 28.99 & 29.76 & 24.66 & 23.79 & 30.80\\
 & SmoothQuant & 50.99 & 32.80 & 51.52 & 26.80 & 2.02 & 28.74 & 28.49 & 23.63 & 23.82 & 29.87\\
 & GPTQ & 50.36 & 34.29 & 53.32 & 25.40 & 2.23 & 28.39 & 27.95 & 22.27 & 23.37 & 29.74\\
 & QuaRot & 64.01 & 43.24 & 74.70 & 38.20 & 63.94 & 70.39 & 66.84 & 41.13 & 44.70 & 56.35\\
 & SpinQuant & 67.64 & 44.68 & 76.06 & 41.60 & 68.25 & 74.38 & 71.80 & 45.48 & 50.88 & 60.09\\
 & OSTQuant & 67.48 & 44.37 & 76.44 & 42.14 & 69.90 & 75.17 & \underline{74.46} & \underline{46.76} & 52.78 & 61.06\\
 & DartQuant & \underline{69.53} & \textbf{45.50} & \underline{76.82} & \textbf{43.80} & \underline{71.22} & \underline{75.23} & 71.42 & 46.08 & \textbf{54.76} & \underline{61.60}\\
\rowcolor{softviolet}
\cellcolor{white}  & \textbf{\method{}} & \textbf{71.43} & \underline{45.39} & \textbf{77.09} & \underline{43.40} & \textbf{71.24} & \textbf{75.52} & \textbf{76.47} & \textbf{49.32} & \underline{53.56} & \textbf{62.60}\\
\midrule
\multirow[c]{8}{*}{4-4-16} & RTN & 49.41 & 33.62 & 52.23 & 27.20 & 3.43 & 29.24 & 28.49 & 24.15 & 23.44 & 30.13\\
 & SmoothQuant & 48.78 & 33.78 & 51.96 & 24.40 & 2.33 & 28.27 & 28.70 & 23.89 & 23.42 & 29.50\\
 & GPTQ & 50.51 & 33.37 & 51.41 & 25.40 & 2.66 & 28.52 & 27.86 & 24.57 & 22.95 & 29.69\\
 & QuaRot & 66.46 & 43.76 & 76.06 & 38.60 & 66.27 & 72.27 & 70.24 & 41.89 & 48.21 & 58.20\\
 & SpinQuant & 68.90 & 44.83 & 77.15 & \textbf{43.80} & 68.95 & 74.50 & 72.39 & 46.50 & 50.43 & 60.83\\
 & OSTQuant & 69.06 & 45.34 & \underline{77.53} & \underline{42.80} & \textbf{72.54} & 75.64 & \underline{75.19} & \textbf{48.49} & 54.78 & \underline{62.37}\\
 & DartQuant & \underline{70.72} & \underline{45.60} & \textbf{77.64} & 41.60 & 71.57 & \underline{75.95} & 71.68 & 46.33 & \underline{56.00} & 61.90\\
\rowcolor{softviolet}
\cellcolor{white}  & \textbf{\method{}} & \textbf{70.80} & \textbf{45.91} & 77.48 & \underline{42.80} & \underline{71.98} & \textbf{76.26} & \textbf{75.84} & \underline{47.87} & \textbf{56.09} & \textbf{62.78}\\
\midrule
\multirow[c]{8}{*}{4-8-16} & RTN & 70.88 & 45.91 & 79.00 & 44.20 & 68.15 & 77.35 & 74.71 & 49.32 & 54.35 & 62.65\\
 & SmoothQuant & 73.48 & 45.24 & 74.92 & 43.80 & 71.69 & 76.99 & 69.07 & 44.03 & 55.60 & 61.65\\
 & GPTQ & 72.93 & 44.83 & 75.14 & 43.80 & 72.91 & 76.77 & 72.43 & 45.99 & 56.36 & 62.35\\
 & QuaRot & 73.64 & 46.26 & \underline{80.14} & \textbf{44.80} & 74.23 & 77.67 & 75.80 & 50.68 & 59.86 & 64.79\\
 & SpinQuant & \textbf{74.19} & \underline{46.37} & 79.60 & 43.40 & 74.93 & \underline{77.99} & 76.05 & \underline{51.45} & 60.04 & 64.89\\
 & OSTQuant & 72.93 & \underline{46.37} & 79.87 & 43.60 & 74.19 & 75.67 & \textbf{79.17} & \underline{51.45} & 58.66 & 64.66\\
 & DartQuant & \underline{73.95} & 46.06 & \textbf{80.36} & \underline{44.60} & \underline{75.32} & 77.93 & 75.59 & 51.37 & \textbf{60.94} & \underline{65.12}\\
\rowcolor{softviolet}
\cellcolor{white}  & \textbf{\method{}} & 73.32 & \textbf{46.42} & 80.03 & 44.40 & \textbf{75.59} & \textbf{78.27} & \underline{77.31} & \textbf{51.54} & \underline{60.06} & \textbf{65.22}\\
\bottomrule
\end{tabular}%
}
\vspace{0.5em}

\caption{Complete perplexity results on Llama-3-8B. Mean is the arithmetic mean over WikiText-2, PTB, and C4; lower is better. Best and second-best quantized results in each setting are shown in bold and underlined, respectively.}
\label{tab:full_l3_8b_ppl}
\centering
\scriptsize
\setlength{\tabcolsep}{5.8pt}
\renewcommand{\arraystretch}{0.85}
\resizebox{0.75\textwidth}{!}{%
\begin{tabular}{@{}*{6}{c}@{}}
\toprule
Bits & \multirow[c]{2}{*}{Method} & \multirow[c]{2}{*}{WikiText-2} & \multirow[c]{2}{*}{PTB} & \multirow[c]{2}{*}{C4} & \multirow[c]{2}{*}{Mean}\\[-0.25ex]
(W-A-KV) & & & & & \\
\midrule
16-16-16 & Full precision & 6.14 & 11.18 & 9.45 & 8.92\\
\midrule
\multirow[c]{8}{*}{4-4-4} & RTN & 307.07 & 340.00 & 545.76 & 397.61\\
 & SmoothQuant & 432.06 & 489.43 & 1313.93 & 745.14\\
 & GPTQ & 432.83 & 502.92 & 1287.22 & 740.99\\
 & QuaRot & 8.91 & 15.20 & 14.61 & 12.91\\
 & SpinQuant & 8.01 & 13.78 & 13.12 & 11.64\\
 & OSTQuant & 7.54 & 13.34 & 12.24 & 11.04\\
 & DartQuant & \underline{7.46} & \underline{13.08} & \underline{12.10} & \underline{10.88}\\
\rowcolor{softviolet}
\cellcolor{white}  & \textbf{\method{}} & \textbf{7.40} & \textbf{12.98} & \textbf{11.99} & \textbf{10.79}\\
\midrule
\multirow[c]{8}{*}{4-4-16} & RTN & 250.85 & 295.17 & 486.89 & 344.30\\
 & SmoothQuant & 331.27 & 439.00 & 1042.84 & 604.37\\
 & GPTQ & 314.80 & 478.90 & 1084.13 & 625.94\\
 & QuaRot & 8.39 & 14.22 & 13.72 & 12.11\\
 & SpinQuant & 7.94 & 13.52 & 12.94 & 11.47\\
 & OSTQuant & \underline{7.31} & 12.96 & 11.90 & 10.72\\
 & DartQuant & 7.32 & \underline{12.84} & \underline{11.87} & \underline{10.68}\\
\rowcolor{softviolet}
\cellcolor{white}  & \textbf{\method{}} & \textbf{7.26} & \textbf{12.68} & \textbf{11.77} & \textbf{10.57}\\
\midrule
\multirow[c]{8}{*}{4-8-16} & RTN & 7.60 & 13.16 & 12.11 & 10.96\\
 & SmoothQuant & 8.30 & 14.48 & 12.60 & 11.79\\
 & GPTQ & 8.04 & 13.92 & 12.45 & 11.47\\
 & QuaRot & 6.54 & 11.75 & 10.49 & 9.59\\
 & SpinQuant & \textbf{6.49} & 11.75 & \textbf{10.29} & 9.51\\
 & OSTQuant & \underline{6.50} & 11.78 & \textbf{10.29} & 9.52\\
 & DartQuant & \underline{6.50} & \underline{11.72} & \textbf{10.29} & \underline{9.50}\\
\rowcolor{softviolet}
\cellcolor{white}  & \textbf{\method{}} & \underline{6.50} & \textbf{11.66} & \underline{10.31} & \textbf{9.49}\\
\bottomrule
\end{tabular}%
}
\end{table*}
\clearpage

\begin{table*}[!p]
\setlength{\belowcaptionskip}{0pt}
\caption{Complete perplexity results on Llama-3-70B. Mean is the arithmetic mean over WikiText-2, PTB, and C4; lower is better. Best and second-best quantized results in each setting are shown in bold and underlined, respectively.}
\label{tab:full_l3_70b_ppl}
\centering
\scriptsize
\setlength{\tabcolsep}{5.8pt}
\renewcommand{\arraystretch}{0.88}
\resizebox{0.75\textwidth}{!}{%
\begin{tabular}{@{}*{6}{c}@{}}
\toprule
Bits & \multirow[c]{2}{*}{Method} & \multirow[c]{2}{*}{WikiText-2} & \multirow[c]{2}{*}{PTB} & \multirow[c]{2}{*}{C4} & \multirow[c]{2}{*}{Mean}\\[-0.25ex]
(W-A-KV) & & & & & \\
\midrule
16-16-16 & Full precision & 2.86 & 8.53 & 7.17 & 6.19\\
\midrule
\multirow[c]{8}{*}{4-4-4} & RTN & 397.15 & 398.61 & 421.26 & 405.67\\
 & SmoothQuant & 358.71 & 396.99 & 439.58 & 398.43\\
 & GPTQ & 378.32 & 380.60 & 387.23 & 382.05\\
 & QuaRot & 7.68 & 15.40 & 14.58 & 12.55\\
 & SpinQuant & 6.12 & 12.18 & 12.24 & 10.18\\
 & OSTQuant & \underline{4.91} & \textbf{9.83} & \underline{9.54} & \underline{8.09}\\
 & DartQuant & 5.03 & 10.43 & 9.66 & 8.37\\
\rowcolor{softviolet}
\cellcolor{white}  & \textbf{\method{}} & \textbf{4.83} & \underline{9.89} & \textbf{9.41} & \textbf{8.04}\\
\midrule
\multirow[c]{8}{*}{4-4-16} & RTN & 382.37 & 370.90 & 413.49 & 388.92\\
 & SmoothQuant & 401.13 & 498.16 & 363.48 & 420.92\\
 & GPTQ & 340.20 & 462.90 & 363.57 & 388.89\\
 & QuaRot & 7.41 & 14.80 & 14.06 & 12.09\\
 & SpinQuant & 5.97 & 11.65 & 11.26 & 9.63\\
 & OSTQuant & \underline{4.82} & \textbf{9.76} & \underline{9.36} & \underline{7.98}\\
 & DartQuant & 4.95 & 10.30 & 9.49 & 8.25\\
\rowcolor{softviolet}
\cellcolor{white}  & \textbf{\method{}} & \textbf{4.76} & \underline{9.78} & \textbf{9.27} & \textbf{7.94}\\
\midrule
\multirow[c]{8}{*}{4-8-16} & RTN & 4.46 & 9.54 & 8.60 & 7.53\\
 & SmoothQuant & 4.17 & 9.36 & 8.45 & 7.33\\
 & GPTQ & 4.16 & 9.33 & 8.44 & 7.31\\
 & QuaRot & 3.81 & 9.02 & 7.94 & 6.92\\
 & SpinQuant & 3.50 & 8.86 & \underline{7.71} & 6.69\\
 & OSTQuant & \underline{3.49} & \underline{8.83} & 7.72 & 6.68\\
 & DartQuant & \textbf{3.48} & \underline{8.83} & \textbf{7.70} & \underline{6.67}\\
\rowcolor{softviolet}
\cellcolor{white}  & \textbf{\method{}} & 3.51 & \textbf{8.68} & 7.73 & \textbf{6.64}\\
\bottomrule
\end{tabular}%
}
\end{table*}
\clearpage

\FloatBarrier
\clearpage
\appsection{Supplementary Experiments}{app:supp_experiments}

\appsubsection{Calibration-Seed Variability}{app:supp_seeds}

 We repeat calibration on Llama-3-8B at W4A4KV4 using seeds $0$, $42$, and $123$. Within each seed, both \method{} variants share $R_1/R_2$ and the quantization settings. The fixed-FHT variant uses a fixed Hadamard transform at $R_4$; the full variant learns $R_4$. Table~\ref{tab:supp_seeds} reports per-seed values and the mean and sample standard deviation across seeds. The accuracy differences in the last column are computed against DartQuant at the same seed before aggregation.

\begin{table}[!htbp]
\centering
\caption{\textbf{Calibration-seed variability on Llama-3-8B at W4A4KV4.} The final column gives the paired difference from DartQuant in percentage points (pp).}
\label{tab:supp_seeds}
\small\setlength{\tabcolsep}{3.3pt}
\resizebox{\linewidth}{!}{%
\begin{tabular}{@{}ccccccc@{}}
\toprule
Seed & Method & WikiText-2 & PTB & C4 & 0-shot$_9$ (\%) & $\Delta$ (pp)\\
\midrule
\multirow{4}{*}{0} & QuaRot & 8.91 & 15.20 & 14.61 & 56.35 & $-5.25$\\
 & DartQuant & 7.46 & 13.08 & 12.10 & 61.60 & --\\
 & \method{} (fixed FHT) & 7.43 & 13.03 & 12.04 & 62.34 & $+0.74$\\
 & \method{} & \textbf{7.40} & \textbf{12.98} & \textbf{11.99} & \textbf{62.60} & $\bm{+1.00}$\\
\midrule
\multirow{4}{*}{42} & QuaRot & 9.02 & 15.26 & 14.55 & 56.47 & $-5.63$\\
 & DartQuant & 7.44 & 12.94 & 12.06 & 62.10 & --\\
 & \method{} (fixed FHT) & 7.45 & \textbf{12.91} & 12.03 & 62.49 & $+0.39$\\
 & \method{} & \textbf{7.37} & 12.95 & \textbf{11.97} & \textbf{62.93} & $\bm{+0.83}$\\
\midrule
\multirow{4}{*}{123} & QuaRot & 9.04 & 15.67 & 14.78 & 55.83 & $-5.21$\\
 & DartQuant & 7.45 & 13.14 & 12.12 & 61.04 & --\\
 & \method{} (fixed FHT) & 7.43 & \textbf{12.84} & 12.06 & 61.68 & $+0.64$\\
 & \method{} & \textbf{7.42} & 12.88 & \textbf{12.03} & \textbf{62.01} & $\bm{+0.97}$\\
\midrule
\multicolumn{7}{@{}l}{\textit{Across seeds (mean $\pm$ sample standard deviation)}}\\[2pt]
 & QuaRot & $8.99\pm0.07$ & $15.38\pm0.26$ & $14.65\pm0.12$ & $56.22\pm0.34$ & $-5.36\pm0.23$\\
 & DartQuant & $7.45\pm0.01$ & $13.05\pm0.10$ & $12.09\pm0.03$ & $61.58\pm0.53$ & --\\
 & \method{} (fixed FHT) & $7.44\pm0.01$ & $\bm{12.93\pm0.10}$ & $12.04\pm0.02$ & $62.17\pm0.43$ & $+0.59\pm0.18$\\
 & \method{} & $\bm{7.40\pm0.03}$ & $12.94\pm0.05$ & $\bm{12.00\pm0.03}$ & $\bm{62.51\pm0.47}$ & $\bm{+0.93\pm0.09}$\\
\bottomrule
\end{tabular}%
}
\end{table}

Relative to DartQuant, full \method{} improves 0-shot$_9$ by $1.00$, $0.83$, and $0.97$ pp, yielding a paired gain of $0.93\pm0.09$ pp. It also lowers mean PPL across the three corpora at every seed, with lower PPL in eight of the nine corpus--seed comparisons. Relative to fixed FHT with the same $R_1/R_2$, learning $R_4$ improves accuracy by $0.26$, $0.44$, and $0.33$ pp, or $0.34\pm0.09$ pp across seeds.

\FloatBarrier
\appsubsection{Online Rotation Objectives and Error Propagation}{app:supp_objectives}

\textbf{Parameterization and objective.} FlatQuant~\citep{sun2024flatquant} jointly fits transformations, scales, and clipping thresholds against a block-level output loss. Our Stage II learns only the online rotation at each MLP interface. We toggle the projection term for Householder and Givens $R_4$ on Llama-3-8B at W4A4KV4 (seed $0$). All four runs retain activation reconstruction and share the FHT base, trainable parameter count, frozen $R_1/R_2$, Stage-II cache, and training budget. Table~\ref{tab:supp_factorial} reports the accuracy gain from enabling projection guidance within each parameterization. With projection guidance enabled, Householder is $0.19$ pp higher in accuracy and $0.02$ lower in mean PPL than Givens.

\begin{table}[!htbp]
\centering
\caption{\textbf{Parameter-matched $R_4$ ablation.} The last column measures the effect of enabling projection guidance within each parameterization.}
\label{tab:supp_factorial}
\small
\begin{tabular}{@{}ccccc@{}}
\toprule
$R_4$ parameterization & Projection term & Mean PPL & 0-shot$_9$ (\%) & $\Delta$ (pp)\\
\midrule
Givens & Off & 10.82 & 62.22 & --\\
Givens & On & 10.81 & 62.41 & $+0.19$\\
Householder & Off & \textbf{10.79} & 62.22 & --\\
Householder & On & \textbf{10.79} & \textbf{62.60} & $\bm{+0.38}$\\
\bottomrule
\end{tabular}
\end{table}

\textbf{Single-site diagnostic.} At fixed block input and residual, the full down-projection output error equals the local block-output error. The rank-$r$ term in Eq.~(\ref{eq:r4objectivemain}) approximates this error. On Llama-3-8B, we enable A4 at one down-projection input at a time and retain 16-bit weights and KV cache. For each prespecified layer, we use the same 16 held-out sequences, totaling 2,032 token positions. We compute Spearman's $\rho$ within each sequence between a token's local error and the relative squared error of its final logits, then take the median across sequences. Table~\ref{tab:supp_correlation} compares activation-space error with error after the immediate projection. The projected error has the higher median correlation at all three tested sites. This measures the usefulness of the local error for ranking token-level output deviations under a single-site perturbation.

\begin{table}[!htbp]
\centering
\caption{\textbf{Median per-sequence rank correlation with final-logit error.} Layer indices are zero-based.}
\label{tab:supp_correlation}
\small
\begin{tabular}{@{}ccc@{}}
\toprule
Layer & Activation quantization error ($\rho$) & Immediate projection error ($\rho$)\\
\midrule
16 & 0.659 & \textbf{0.669}\\
20 & 0.648 & \textbf{0.685}\\
28 & 0.704 & \textbf{0.748}\\
\bottomrule
\end{tabular}
\end{table}

\textbf{Deeper reconstruction targets.} We keep the $R_4$ parameterization, activation reconstruction term, and Stage-II optimization steps fixed, and compare immediate down-projection reconstruction with reconstruction of the output after four or eight blocks. The runs use Llama-3-8B at W4A4KV4 with seed $0$. In Table~\ref{tab:supp_multiblock}, the immediate target gives the lowest mean PPL and highest 0-shot$_9$ accuracy among the three targets under the matched step budget.

\begin{table}[!htbp]
\centering
\caption{\textbf{Additional Stage-II reconstruction targets.} All runs include activation reconstruction. Differences are relative to the immediate target.}
\label{tab:supp_multiblock}
\small
\begin{tabular}{@{}ccccc@{}}
\toprule
Additional target & Mean PPL & $\Delta$ PPL & 0-shot$_9$ (\%) & $\Delta$ (pp)\\
\midrule
Immediate down-projection & \textbf{10.79} & -- & \textbf{62.60} & --\\
Output after 4 blocks & 10.86 & $+0.07$ & 62.37 & $-0.23$\\
Output after 8 blocks & 10.82 & $+0.03$ & 62.22 & $-0.38$\\
\bottomrule
\end{tabular}
\end{table}

\FloatBarrier
\appsubsection{End-to-End Calibration Cost}{app:supp_calibration}

We compare the rotation-calibration pipelines on Llama-3-8B at W4A4KV4 (seed $0$), using one RTX A6000 per run. Within each pair, we rerun DartQuant with the same calibration settings and learned rotation sites as MirrorQuant. In the learned-$R_4$ pair, we extend the DartQuant pipeline with a learned dense rotation. The measured time includes data preparation, rotation learning, and Stage-II cache construction where applicable. GPU-hours are the elapsed minutes divided by 60.

\begin{table}[!htbp]
\centering
\caption{\textbf{Calibration cost under matched settings.} Stage I lists data preparation / $R_1$ training / $R_2$ training. Stage II lists cache construction / $R_4$ training. Peak GPU memory is listed for Stage I / Stage II / the full run. $\Delta$ compares accuracy with DartQuant within each pair.}
\label{tab:supp_calibration}
\small\setlength{\tabcolsep}{3pt}
\resizebox{\linewidth}{!}{%
\begin{tabular}{@{}cccccccccc@{}}
\toprule
Method & Online $R_4$ & Stage I (min) & Stage II (min) & Total (min) & GPU-h & Peak (GiB) & Mean PPL & 0-shot$_9$ (\%) & $\Delta$ (pp)\\
\midrule
DartQuant & Fixed FHT & \textbf{14.3}/\textbf{6.9}/\textbf{10.8} & -- & \textbf{32.0} & \textbf{0.533} & \textbf{16.39}/--/\textbf{16.39} & 10.85 & 61.75 & --\\
\method{} & Fixed FHT & \textbf{14.3}/7.3/11.5 & -- & 33.1 & 0.552 & 26.68/--/26.68 & \textbf{10.83} & \textbf{62.34} & $\bm{+0.59}$\\
\midrule
DartQuant & Learned dense & \textbf{14.3}/\textbf{6.9}/\textbf{10.8} & \textbf{9.2}/10.1 & 51.3 & 0.855 & \textbf{16.39}/20.53/\textbf{20.53} & 10.81 & 62.09 & --\\
\method{} & Householder & \textbf{14.3}/7.3/11.5 & 10.6/\textbf{7.5} & \textbf{51.2} & \textbf{0.853} & 26.68/\textbf{17.28}/26.68 & \textbf{10.79} & \textbf{62.60} & $\bm{+0.51}$\\
\bottomrule
\end{tabular}%
}
\end{table}

\method{} gains $0.59$ pp with fixed FHT and $0.51$ pp when both pipelines learn $R_4$, at comparable total calibration times within each pair. In the learned-$R_4$ comparison, Stage II takes $18.1$ versus $19.3$ minutes and peaks at $17.28$ versus $20.53$ GiB. The full-run peak for \method{} occurs in Stage I and remains higher ($26.68$ versus $20.53$ GiB in Table~\ref{tab:supp_calibration}).

\FloatBarrier
\appsubsection{Online \texorpdfstring{$R_4$}{R4} Deployment Comparisons}{app:supp_online}

 We benchmark fixed FHT, learned dense $R_4$, FlatQuant-style Kronecker, and \method{} on Llama-2-7B, Llama-2-13B, and Llama-3-8B at W4A4KV4. Within each model, the upstream rotations $R_1/R_2$ and quantization settings are fixed. The dense alternative is learned for this comparison. Table~\ref{tab:supp_online} reports 0-shot$_9$ and latency for the deployed variants.

For the Kronecker alternative~\citep{sun2024flatquant}, we replace only online $R_4$ with a FlatQuant-style transform matched to \method{}'s $R_4$ in trainable parameter count, then calibrate it separately on each model.

\textbf{Fusion and timing.} \method{} fuses the FHT and Householder $R_4$ path with per-token A4 quantization. The Kronecker alternative uses a fused Kronecker GEMM+A4 kernel. We use one RTX A6000 per model, GPTQ weights, BF16 computation, and batch size one. End-to-end prefill uses a 2,048-token prompt; decode uses 32 cached single-token forwards with fixed token IDs, with latency reported per token. End-to-end numbers are medians over 10 runs after three warm-ups. Operator timing measures the layer-16 $R_4$ and activation quantization/dequantization path before the down-projection GEMM, using 2,048 tokens for prefill and one for decode. Operator numbers are medians over 100 runs after 30 warm-ups. This supplementary benchmark uses a separate protocol from the depth study in Table~\ref{tab:measured_efficiency}, which uses a dense structural reference.

\begin{table}[!htbp]
\centering
\caption{\textbf{Online $R_4$ alternatives at W4A4KV4.} E2E measures full-model latency and Op.\ measures the $R_4$+A4 path. Latencies are in ms, with E2E decode in ms/token. Accuracy differences are relative to fixed FHT for the same model.}
\label{tab:supp_online}
\small\setlength{\tabcolsep}{3.5pt}
\resizebox{\linewidth}{!}{%
\begin{tabular}{@{}cccccccc@{}}
\toprule
Model & Online $R_4$ & E2E prefill & E2E decode & Op.\ prefill & Op.\ decode & 0-shot$_9$ (\%) & $\Delta$ (pp)\\
\midrule
\multirow{4}{*}{Llama-2-7B} & Fixed FHT & \textbf{602.62} & 195.76 & 0.637 & \textbf{0.100} & 58.17 & --\\
 & Learned dense & 712.72 & 199.36 & 4.217 & 0.384 & \textbf{58.62} & $\bm{+0.45}$\\
 & FlatQuant-style Kronecker & 605.42 & \textbf{191.35} & \textbf{0.587} & \textbf{0.100} & 58.40 & $+0.23$\\
 & \method{} & 606.76 & 192.85 & 0.668 & \textbf{0.100} & 58.58 & $+0.41$\\
\midrule
\multirow{4}{*}{Llama-2-13B} & Fixed FHT & \textbf{987.29} & 249.17 & 0.632 & \textbf{0.104} & 62.24 & --\\
 & Learned dense & 1237.08 & 250.56 & 6.453 & 0.564 & 62.68 & $+0.44$\\
 & FlatQuant-style Kronecker & 998.79 & \textbf{248.11} & 0.651 & 0.109 & 62.48 & $+0.24$\\
 & \method{} & 1008.17 & 249.82 & \textbf{0.623} & 0.106 & \textbf{62.79} & $\bm{+0.55}$\\
\midrule
\multirow{4}{*}{Llama-3-8B} & Fixed FHT & \textbf{539.02} & 175.91 & \textbf{0.376} & 0.095 & 62.34 & --\\
 & Learned dense & 739.81 & 179.63 & 6.882 & 0.603 & 62.53 & $+0.19$\\
 & FlatQuant-style Kronecker & 549.06 & 176.11 & 0.650 & 0.092 & 62.47 & $+0.13$\\
 & \method{} & 543.66 & \textbf{174.48} & 0.559 & \textbf{0.087} & \textbf{62.60} & $\bm{+0.26}$\\
\bottomrule
\end{tabular}%
}
\end{table}

\textbf{Comparison with learned dense and Kronecker.} Relative to learned dense $R_4$, the absolute accuracy difference is at most $0.11$ pp and end-to-end prefill latency falls by $14.9$--$26.5\%$. The operator-level decode latency is lower on all three models. Relative to the fused Kronecker alternative, \method{} gains $0.18$, $0.31$, and $0.13$ pp, respectively, with less than $1\%$ difference in end-to-end prefill and decode latency for each model. At operator level, Kronecker has lower prefill latency on Llama-2-7B. \method{} has lower operator prefill and decode latency on Llama-2-13B and Llama-3-8B.

\textbf{Comparison with fixed Hadamard across bit settings.} Learning $R_4$ improves 0-shot$_9$ by $0.26$--$0.55$ pp across the three W4A4KV4 models. On Llama-3-8B, the gain persists at W4A4KV16 and W4A8KV16 ($0.47$ and $0.18$ pp), with similar end-to-end prefill and operator-level decode latency to fixed FHT (Table~\ref{tab:supp_online_kv16}). The operator columns measure $R_4$ plus activation quantization at the stated activation bit width.

\setlength{\intextsep}{9pt plus 1pt minus 1pt}
\setlength{\textfloatsep}{10pt plus 1pt minus 1pt}
\setlength{\abovecaptionskip}{4pt}
\setlength{\belowcaptionskip}{6pt}
\begin{table}[!htbp]
\centering
\caption{\textbf{Learned $R_4$ versus fixed FHT on Llama-3-8B with a 16-bit KV cache.} Operator timings include A4 in W4A4KV16 and A8 in W4A8KV16.}
\label{tab:supp_online_kv16}
\small\setlength{\tabcolsep}{4pt}
\resizebox{0.93\linewidth}{!}{%
\begin{tabular}{@{}ccccccc@{}}
\toprule
Precision & Online $R_4$ & E2E prefill (ms) & Op.\ prefill (ms) & Op.\ decode (ms) & 0-shot$_9$ (\%) & $\Delta$ (pp)\\
\midrule
\multirow{2}{*}{W4A4KV16} & Fixed FHT & \textbf{499.10} & \textbf{0.380} & \textbf{0.101} & 62.31 & --\\
 & \method{} & 504.72 & 0.634 & 0.102 & \textbf{62.78} & $\bm{+0.47}$\\
\midrule
\multirow{2}{*}{W4A8KV16} & Fixed FHT & \textbf{500.87} & \textbf{0.380} & \textbf{0.099} & 65.04 & --\\
 & \method{} & 507.51 & 0.618 & 0.101 & \textbf{65.22} & $\bm{+0.18}$\\
\bottomrule
\end{tabular}%
}
\end{table}

\FloatBarrier
\appsubsection{Structured Quantization Baselines}{app:supp_structured}

 We evaluate ButterflyQuant~\citep{xu2025butterflyquant}, RUQuant~\citep{liu2026ruquant}, and \method{} on the same Llama-3-8B checkpoint at W4A4KV4 with the same PPL and nine-task accuracy metrics. Table~\ref{tab:supp_structured} compares complete methods. \method{} improves 0-shot$_9$ over RUQuant by $2.97$ pp and over ButterflyQuant by $3.78$ pp, while lowering mean PPL by $0.17$ and $1.02$, respectively. HARP~\citep{zagitov2026harp} reports controlled results with weight-only backends; a direct comparison would require a common weight, activation, and KV-cache precision.

\begin{table}[!htbp]
\centering
\caption{\textbf{Structured quantization baselines on Llama-3-8B.} Mean PPL averages WikiText-2, PTB, and C4. $\Delta$ uses RUQuant as the quantized reference. Bold marks the best quantized result in each metric.}
\label{tab:supp_structured}
\small
\begin{tabular}{@{}ccccc@{}}
\toprule
Method & Mean PPL & $\Delta$ PPL & 0-shot$_9$ (\%) & $\Delta$ (pp)\\
\midrule
Full precision & 8.92 & -- & 66.04 & --\\
ButterflyQuant & 11.81 & $+0.85$ & 58.82 & $-0.81$\\
RUQuant & 10.96 & -- & 59.63 & --\\
\method{} & \textbf{10.79} & $\bm{-0.17}$ & \textbf{62.60} & $\bm{+2.97}$\\
\bottomrule
\end{tabular}
\end{table}

\FloatBarrier
\appsubsection{Reasoning-Model Evaluation}{app:supp_reasoning}

Prior work documents task-dependent degradation in quantized reasoning models and failures during long generation on Ascend~\citep{Hurt_Reasoning,Reasoning_NPU}. To test transfer from short WikiText-2 calibration, we evaluate DeepSeek-R1-Distill-Qwen-7B on mathematical, scientific, and coding tasks. The two quantized methods use W4A4KV16, which keeps the KV cache at 16 bits and isolates weight--activation quantization.

Following the Ascend evaluation protocol of \citet{Reasoning_NPU}, we run the BF16 reference, FlatQuant, and \method{} locally on Ascend 910C with vLLM-Ascend. The runs use temperature $0.6$, top-$p$ $0.95$, seed $42$, and a sequence-length limit of 32,768 tokens. We generate one response per problem for MATH-500 (500), AIME-120 (120 distinct problems from 2022--2025), GPQA-Diamond (198), and the LiveCodeBench \texttt{code\_generation\_lite} \texttt{v4\_v5} split (268, pass@1).

\begin{table}[!htbp]
\centering
\caption{\textbf{Generation-based evaluation on DeepSeek-R1-Distill-Qwen-7B.} Scores are in percent. $\Delta$ is \method{} minus FlatQuant in percentage points. Bold marks the better quantized score per benchmark.}
\label{tab:supp_reasoning}
\small\setlength{\tabcolsep}{4pt}
\begin{tabular}{@{}ccccc@{}}
\toprule
Method & MATH-500 & AIME-120 & GPQA-Diamond & LiveCodeBench\\
\midrule
BF16 & 93.20 & 48.33 & 48.48 & 33.58\\
FlatQuant & 92.00 & 37.50 & 43.43 & 28.73\\
\method{} & \textbf{92.80} & \textbf{38.33} & \textbf{46.46} & \textbf{29.48}\\
$\Delta$ & $+0.80$ & $+0.83$ & $+3.03$ & $+0.75$\\
\bottomrule
\end{tabular}
\end{table}

In Table~\ref{tab:supp_reasoning}, \method{} scores higher than FlatQuant on all four benchmarks, with gains of $0.80$, $0.83$, $3.03$, and $0.75$ pp in table order. The gaps to BF16 are $0.40$, $10.00$, $2.02$, and $4.10$ pp, respectively. The results characterize the transfer of short-sequence calibration to this reasoning checkpoint at W4A4KV16.

\FloatBarrier

\end{document}